\documentclass[11pt,a4paper]{article}
\usepackage[margin=25mm,top=25mm,bottom=25mm,headheight=14pt,headsep=13pt,footskip=28pt]{geometry}
\usepackage[T1]{fontenc}
\usepackage[utf8]{inputenc}
\usepackage{amsmath,amssymb}
\usepackage{newtxtext,newtxmath}
\usepackage[scaled=0.94]{helvet}
\usepackage{microtype}
\usepackage{graphicx,booktabs,algorithm,algorithmic}
\usepackage{placeins,needspace,etoolbox,enumitem}
\usepackage{fancyhdr,titlesec,caption}
\usepackage[numbers,sort&compress]{natbib}
\usepackage{xcolor}
\usepackage[hyphens]{url}
\definecolor{ink}{HTML}{17354C}
\definecolor{link}{HTML}{145A77}
\definecolor{quiet}{HTML}{496071}
\usepackage[unicode,colorlinks=true,linkcolor=link,citecolor=link,urlcolor=link,bookmarksnumbered=true]{hyperref}
\usepackage{bookmark}
\hypersetup{pdftitle={ReTree: Reusing Target-Scored Branches for Training-Free Speculative Decoding to Accelerate LLM Inference},pdfauthor={Yongji Long, Jintao Li, Hanlin Xu, Shijun Liang, Yaojie Zhang, Chengjun Zhan, Fengyu Sun, Yun Li},
 pdfkeywords={Large language models, speculative decoding, tree verification, path guidance, sibling recovery}}
\newcommand{\method}{ReTree}
\setlist[itemize]{leftmargin=1.6em,topsep=4pt,itemsep=2pt,parsep=0pt}
\titleformat{\section}{\large\bfseries\color{ink}}{\thesection}{.65em}{}
\titleformat{\subsection}{\normalsize\bfseries}{\thesubsection}{.65em}{}
\titleformat{\paragraph}[runin]{\normalsize\bfseries}{}{0pt}{}[.]
\titlespacing*{\section}{0pt}{14pt plus 3pt minus 2pt}{6pt}
\titlespacing*{\subsection}{0pt}{11pt plus 2pt minus 1pt}{4pt}
\titlespacing*{\paragraph}{0pt}{7pt plus 1pt minus 1pt}{.55em}
\AtBeginEnvironment{algorithm}{\small\raggedright}
\AtBeginEnvironment{thebibliography}{\small}
\newcommand{\aff}[1]{\textsuperscript{#1}}
\title{ReTree: Reusing Target-Scored Branches for Training-Free Speculative Decoding to Accelerate LLM Inference}
\author{Yongji Long, Jintao Li, Hanlin Xu, Shijun Liang, Yaojie Zhang, Chengjun Zhan, Fengyu Sun, Yun Li}
\date{}

\begin{document}
\thispagestyle{plain}
\pdfbookmark[1]{ReTree}{title}
\begin{center}
{\fontsize{17.6}{21.3}\selectfont\bfseries\color{ink}
ReTree: Reusing Target-Scored Branches for Training-Free\\
Speculative Decoding to Accelerate LLM Inference\par}
\vspace{10pt}
{\fontsize{11.4}{15.2}\selectfont
Yongji Long\aff{1,2}\quad Jintao Li\aff{1,2}\quad Hanlin Xu\aff{3}\quad Shijun Liang\aff{3,4}\\
Yaojie Zhang\aff{1}\quad Chengjun Zhan\aff{3}\quad Fengyu Sun\aff{3,*}\quad Yun Li\aff{1,2,5,*}\par}
\vspace{5pt}
{\fontsize{9.7}{12.2}\selectfont
\aff{1}University of Electronic Science and Technology of China\\
\aff{2}Shenzhen Institute for Advanced Study, UESTC\\
\aff{3}HiSilicon (Shanghai) Technologies CO., LTD\\
\aff{4}Biomedical Engineering, Michigan State University\\
\aff{5}i4AI Ltd\par}
\vspace{4pt}
{\small \aff{*}Correspondence: \href{mailto:sunfengyu@huawei.com}{sunfengyu@huawei.com}\quad
\href{mailto:Yun.Li@i4ai.org}{Yun.Li@i4ai.org}\par}
\end{center}
\vspace{1pt}
\begingroup
\setlength{\parindent}{0pt}
\leftskip=12pt \rightskip=12pt
{\centering\bfseries\color{ink}Abstract\par}
\vspace{4pt}
\small
Speculative decoding accelerates large language model inference by drafting
tokens cheaply and verifying them in parallel. When exact tree verification
stops at a mismatch, the decoder can leave a target-supported sibling and its
already scored descendants unused. We propose \method{}, a
training-free decoder that checks how often a candidate appeared at a
mismatch with the same target token, compares their target probabilities
at the current node, and applies a stop-token guard. \method{} continues
along a recovered branch using the original logits within the same tree
budget. A request-local path prior guides candidate allocation.
At temperature 0 with a 16-node budget, \method{} achieves
9.3--10.5\% higher decoding speedup and 11.8--12.9\% greater mean accepted length
than DDTree, averaged over seven tasks on Qwen3-4B and Qwen3-8B. On 400 held-out
MATH-500 problems, greedy accuracy remains close to DDTree's on both models.
On Qwen3-4B, the speedup advantage over DominoTree is more pronounced at
larger tree budgets.
The ablations show a speed gain from sibling recovery.
Code is available at \url{https://github.com/Adamlong3/ReTree}.
\par
\endgroup

\section{Introduction}

Speculative decoding reduces the cost of large language model (LLM) inference by
drafting future tokens cheaply and verifying them in parallel with the target model
\citep{stern2018blockwise,leviathan2023speculative,chen2023speculative}.
Tree speculative decoding extends this approach to multiple continuations.
By organizing candidates into a tree and verifying all selected nodes with
tree attention, the target can follow the branch that matches its posterior
\citep{miao2024specinfer,cai2024medusa,li2024eagle2,chen2024sequoia}.
Yet some of the scores computed in that pass can go unused. When the
target-selected token is absent from the current node's children, exact
tree following stops. A different child may still have target support,
and its descendants have already been scored. We ask how much decoding
progress these previously scored nodes can provide under a fixed tree budget.

Autoregressive drafters and feature heads model token dependencies but incur
sequential or structural overhead \citep{cai2024medusa,li2024eagle,li2025eagle3}.
DFlash predicts a block in one pass, reducing proposal cost while leaving its
position-wise distributions independent of earlier sampled block tokens
\citep{chen2026dflash}. Domino, DSpark, DominoTree, and JetSpec add causal,
semi-autoregressive, or branch-correction components to address this limitation,
with additional training and construction costs
\citep{huang2026domino,cheng2026dspark,hu2026jetspec,lin2026dominotree}.
DDTree builds a tree from parallel per-position distributions under a node
budget \citep{ringel2026ddtree}. In a serving system, speculative nodes
consume target-side sequence length, memory bandwidth, and batching
capacity \citep{kwon2023vllm,zheng2024sglang}. Increasing the tree size often
raises accepted length, but after a point the extra verification work can
reduce realized speedup. We study fixed-budget decoding through time per
output token and task quality, with pre-verification work per accepted
token as a diagnostic of construction cost.

\begin{figure}[!htbp]
\centering
\includegraphics[width=0.79\linewidth]{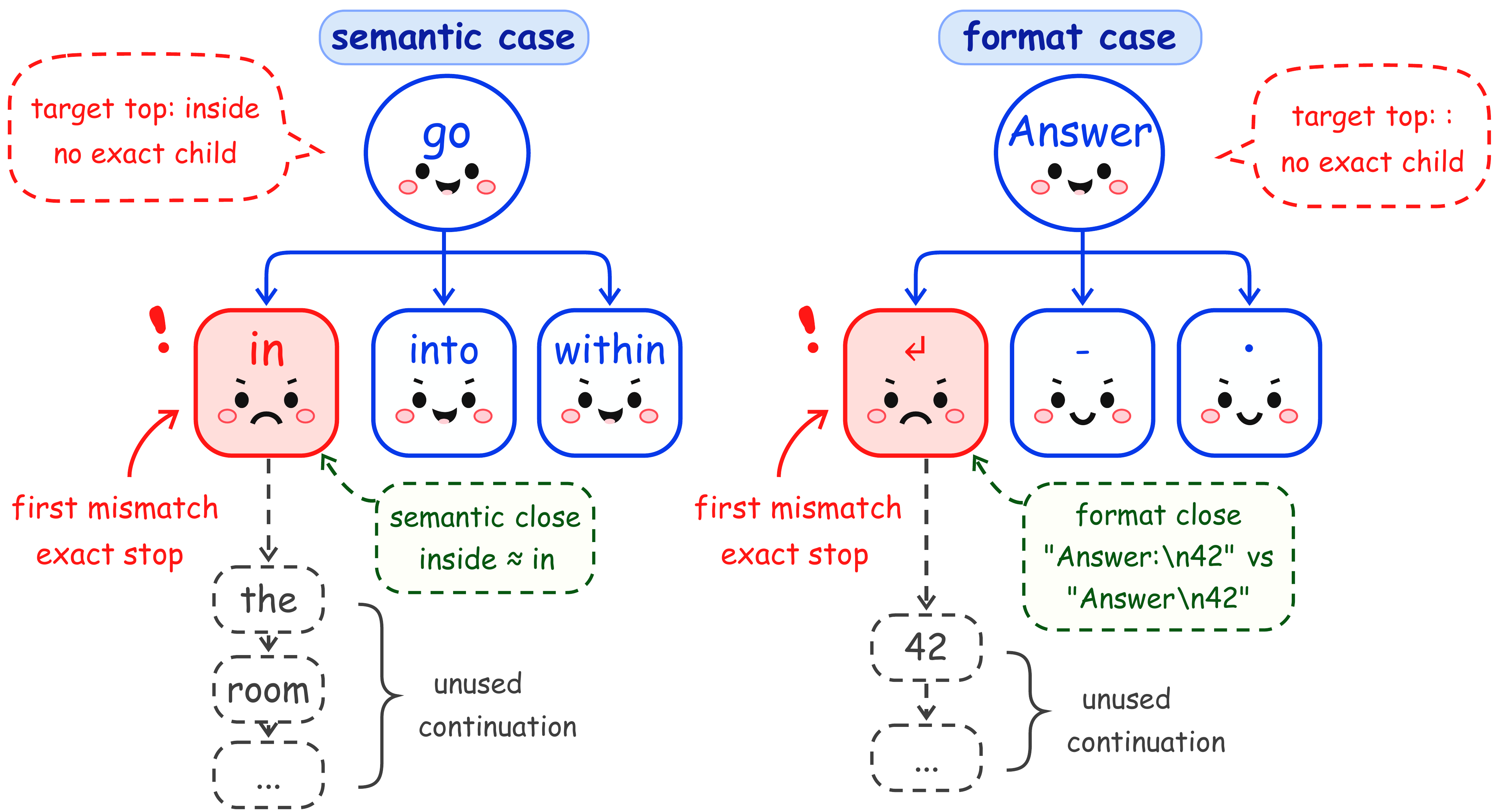}
\caption{Illustrative lexical and formatting near misses at an exact tree
stop. The tree lacks the target-selected child in both cases. The highlighted
existing child leads to a continuation that the target has already scored.
Target support does not imply semantic equivalence. OpenAI Codex assisted with redrawing the schematic.}
\label{fig:mismatch}
\end{figure}

Figure~\ref{fig:mismatch} illustrates lexical and formatting alternatives
that can still receive target support at a mismatch. A replacement can
change the generated token sequence, so deciding when to reuse such a
candidate requires both a guarded commit rule and a task-level quality
evaluation.

We propose \method{}, a training-free, tree-local sibling recovery policy.
When exact following fails, it may select an existing child that passes a
historical frequency gate, a current target probability-ratio gate, and
stop-token constraints. The verifier then continues along the recovered
branch with logits already computed in the same target pass. A one-time,
forward-only calibration pass initializes the history counts with the
target and draft model parameters held fixed. Request-local n-gram guidance
is a separate construction component that changes which siblings enter
the tree. Figure~\ref{fig:tree-recovery} shows how the two components fit
into one decoding round.

In the 16-node greedy setting, experiments on Qwen3-4B and Qwen3-8B show
gains in both decoding speed and mean accepted length over DDTree. On the
400-problem MATH-500 holdout, greedy accuracy remains close to DDTree's on
both models. The ablation shows speed
gains from recovery, with the effect of path guidance varying with the budget. The budget
sweep further shows that \method{} keeps pre-verification cost per accepted
token nearly flat as the budget grows, whereas correction-head tree
construction becomes increasingly expensive.

\begin{figure}[!htbp]
\centering
\includegraphics[width=0.98\linewidth]{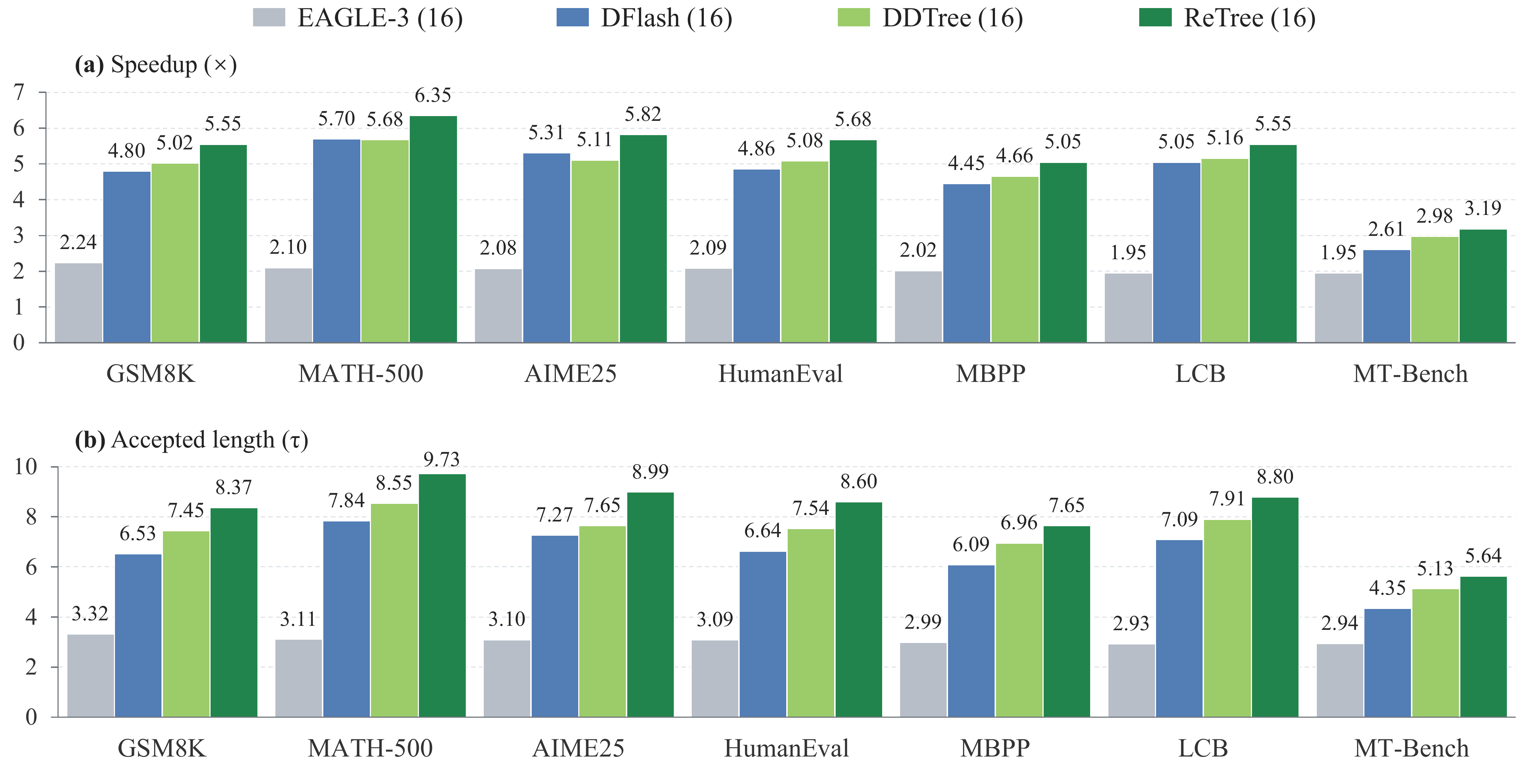}
\caption{Low-budget benchmark on Qwen3-4B at temperature 0.0. Top: decoding
speedup over autoregressive decoding. Bottom: mean accepted length.
DDTree and ReTree use 16 non-root nodes. EAGLE-3 uses 16 candidates,
and DFlash uses block size 16.
\method{} improves both metrics over DDTree on all seven tasks. OpenAI Codex assisted with formatting the benchmark chart.}
\label{fig:benchmark}
\end{figure}

Figure~\ref{fig:benchmark} visualizes the task-level comparison from Table~\ref{tab:main}.

Our contributions are as follows.
\begin{itemize}
    \item We formulate reuse of target-scored siblings as a training-free,
    fixed-budget approximate commit policy, explicitly distinguishing extra
    committed tokens from exact agreement with the target decoder.
    \item We adapt historical frequency, target probability support, and
    stop-token gating to existing tree children. Recovery and continuation
    reuse one ancestor-masked target pass, while request-local path guidance
    provides a separate allocation rule.
    \item We separate construction, verification, and commit costs, and
    evaluate task quality alongside component ablations and relaxed-verification
    operating points. The results characterize how the benefits depend on the
    tree budget.
\end{itemize}
\FloatBarrier

\section{Related Work}

\paragraph{Speculative Decoding and Drafter Design}
Speculative decoding drafts future tokens with a cheaper mechanism and verifies
them with the target model in parallel
\citep{stern2018blockwise,leviathan2023speculative,chen2023speculative}. Existing
systems use autoregressive or distilled drafters
\citep{sun2023spectr,zhou2024distillspec,liu2023online,he2024rest}, attach
multi-token heads \citep{cai2024medusa,ankner2024hydra}, reuse target hidden
states \citep{li2024eagle,li2025eagle3}, or exploit early exits and shallow
subnetworks \citep{elhoushi2024layerskip,liu2024kangaroo}. These methods mainly
improve proposal quality or proposal latency. \method{} instead asks how much
of an already verified tree can be converted into committed tokens.

\paragraph{Parallel Block Drafting and Path Dependence}
Parallel block drafters reduce proposal latency by predicting multiple
positions in one pass. DFlash produces a full block of logits from target
features \citep{chen2026dflash}, following a broader line of discrete and block
diffusion language modeling
\citep{lou2023sedd,nie2025llada,arriola2025blockdiffusion}. DART shows that
parallel-logit trees benefit from local continuity constraints
\citep{liu2026dart}. Domino, DSpark, JetSpec, and DominoTree address weak
intra-block or branch dependency with causal heads, semi-autoregressive
modules, confidence scheduling, or branch correction
\citep{huang2026domino,cheng2026dspark,hu2026jetspec,lin2026dominotree}.
\method{} uses a request-local prior for candidate allocation. This component
does not repair the block drafter's conditional distributions, and its effect
on committed length is distinct from the speed gain due to relaxed verification.

\paragraph{Tree Verification and Node Budgets}
Tree verification allocates speculative capacity to multiple continuations.
SpecInfer organizes candidates as a tree for serving \citep{miao2024specinfer};
Medusa and EAGLE variants verify head combinations or dynamic trees
\citep{cai2024medusa,li2024eagle2}; Sequoia studies hardware-aware tree
structures \citep{chen2024sequoia}. BiTA uses parameter-efficient bidirectional
tuning for semi-autoregressive drafting and verifies candidates in a tree to
preserve greedy outputs \citep{lin2025bita}. OPT-Tree studies objective-driven draft-tree
allocation under a budget \citep{wang2024opttree}, while traversal verification
reduces premature stops by changing the verification order for tree drafts
\citep{weng2025traversal}. DDTree builds a prefix-closed tree directly from
block-draft marginals and verifies it with an ancestor-only mask
\citep{ringel2026ddtree}. Cost-aware and block-iterative variants emphasize that
tree size is a serving resource \citep{zhang2026caddtree,shi2026specblock}.
\method{} keeps the one-pass ancestor-masked verifier, but improves the useful
work obtained from a fixed node budget rather than simply increasing the budget
or adding a branch scorer.

\paragraph{Memory-Based Construction and Relaxed Verification}
Token Recycling reuses target predictions to construct subsequent candidate
trees \citep{luo2025recycling}. Goose combines context matching and transition
statistics in a spine tree, while retaining exact greedy token matching during
verification \citep{jin2026goose}. Graft combines pruning and retrieval to refill
candidate trees without relaxing verification \citep{shen2026graft}. These
methods use memory or retrieval primarily to change the proposal.

CSD combines correction counts with probability-ratio gating to rescue rejected
draft tokens \citep{zhou2026csd}. MARS relaxes verification for a top-two
candidate using a target-logit ratio \citep{song2026mars}. \method{} applies
frequency and target-support gates to children exposed by the active tree at
a mismatch. A recovered child provides a branch along which verification can
resume using precomputed scores. Linear recovery can also reuse target
scores. We compare these approaches using CSD-style recovery on DFlash and
MARS-style verification on DDTree as adapted controls.

\paragraph{Resource-Efficient Edge Inference}
Chen et al.\ \citep{chen2026edgeinference} survey edge LLM inference under
memory, compute, and communication constraints. Zhu et al.\
\citep{zhu2026wirelesscaching} study model caching and task scheduling for
wireless edge inference. These approaches determine which models are
available at the edge and where requests are served. ReTree complements
them by reusing target scores within a decoding round on the selected worker.

\section{Method Overview}

\begin{figure}[!htbp]
\centering
\includegraphics[width=\textwidth]{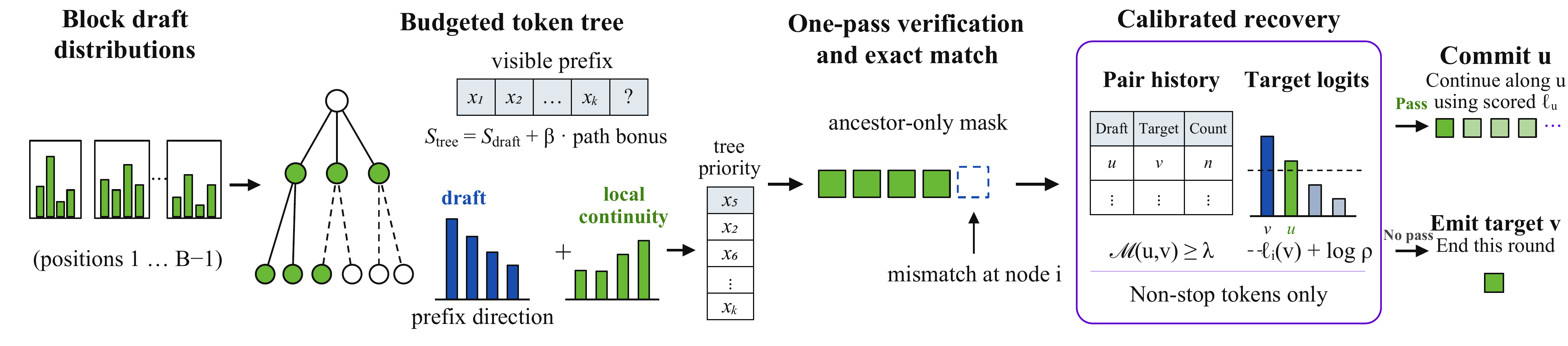}
\caption{Overview of \method{}. Path guidance allocates a fixed node budget
using request-local continuity. A single target pass scores the tree. At a
mismatch, recovery commits an eligible child and continues with its
precomputed logits. If no child passes the gates, the verifier emits the
target token and ends the round. OpenAI Codex assisted with refining the workflow diagram.}
\label{fig:tree-recovery}
\end{figure}

Figure~\ref{fig:tree-recovery} follows one \method{} decoding round from
block drafting and path-guided tree construction to target verification and
token commitment. It also shows where sibling recovery can resume traversal
after exact matching stops.

\subsection{Problem Setup}

Let $M$ be the target language model, $x_{1:t}$ the cached committed prefix, and
$b$ an already selected next target token. The first root comes from prompt
prefill; later roots are the terminal target tokens carried from the preceding
round. A stop root terminates generation before another round is launched.
Selecting $b$ does not require an additional target invocation per round.
A block drafter then provides $L=B-1$ speculative token distributions after the
root:
\begin{equation}
    q_i(\cdot)=D_i(\cdot \mid x_{1:t}, b),\quad i=1,\ldots,L .
\end{equation}
Linear block speculation samples or selects one trajectory from these
distributions and verifies that trajectory. \method{} instead constructs a
prefix-closed tree $\mathcal{T}$ with at most $N$ non-root speculative nodes.
The root is verified with the tree but is not counted in $N$. The target
therefore evaluates at most $N+1$ current tokens in the round.

The goal is to increase committed tokens under this fixed node budget while
bounding the relaxation with target-side evidence. Standard tree verification
commits the longest exact path. \method{} keeps exact following as the first
choice, but adds a guarded approximate step when it stops. Recovery is allowed
only among children already present in $\mathcal{T}$ at the mismatch node.

\subsection{Path-Guided Tree Construction}

\begin{figure}[!htbp]
\centering
\includegraphics[width=0.68\linewidth]{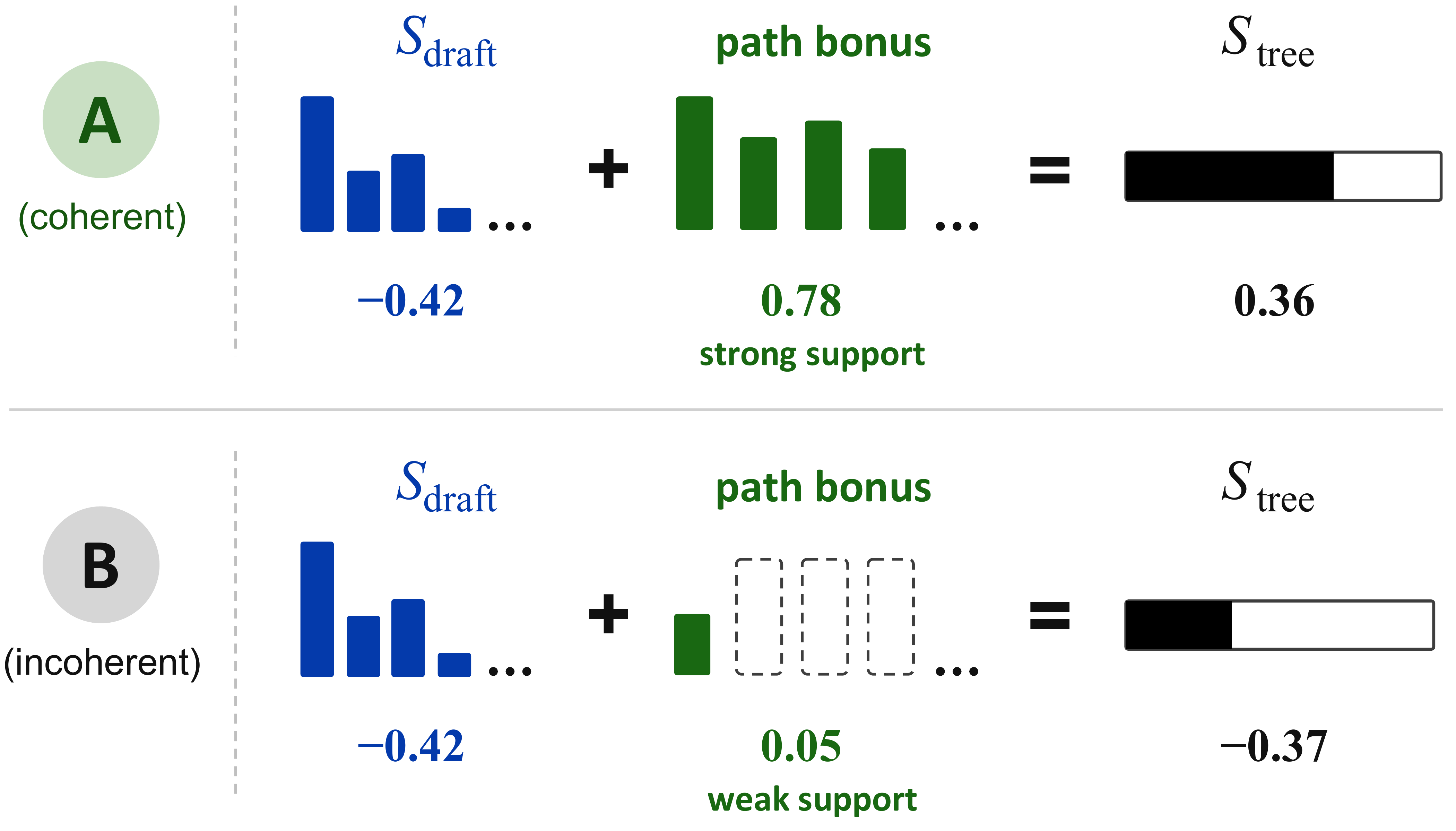}
\caption{Request-local path guidance. The rank-gated n-gram prior prefers
continuations that match local patterns in the current prompt and generated
prefix. The numerical example shows illustrative log scores and the
weighted path bonus. The bars indicate the score ordering schematically. OpenAI Codex assisted with redrawing the schematic.}
\label{fig:path-guidance}
\end{figure}

For a partial continuation $u_{1:d}$ with depth $d\leq L$, the base tree score
is the factorized block-draft score
\begin{equation}
    S_{\mathrm{draft}}(u_{1:d})=\sum_{i=1}^{d}\log q_i(u_i).
    \label{eq:tree-score}
\end{equation}
This score is not an autoregressive target probability; it is a proposal score
used to allocate verification nodes. The weakness of this score is that it
comes from position-wise block marginals: a locally likely token at one depth
may be a poor continuation of the specific branch selected at earlier depths.
\method{} therefore adds a lightweight path-consistency prior computed from the
current request. Let $C(p,a)$ be the number of times token $a$ follows prefix
$p$ inside the visible context window of the same prompt and generated prefix.
For a candidate token $u_i$, we define a bounded path bonus
\begin{equation}
    \begin{array}{rcl}
    B_i(u_i)
    &=& \mathbf{1}\{r_i(u_i)\leq R\}
    \min\!\left(B_{\max}, A_i(u_i)\right),\\[0.45em]
    A_i(u_i)
    &=& \sum_{n=2}^{n_{\max}}\eta^{n-2}
    \log\!\left(1+C(p_{i,n},u_i)\right).
    \end{array}
    \label{eq:path-bonus}
\end{equation}
where $r_i(u_i)$ is the draft rank (starting at 1), $p_{i,n}$ is the
length-$(n-1)$ suffix before $u_i$, and $R$ is a rank cap. The final tree
construction score is
\begin{equation}
    S_{\mathrm{tree}}(u_{1:d})
    = S_{\mathrm{draft}}(u_{1:d})
    + \beta \sum_{i=1}^{d} B_i(u_i).
    \label{eq:path-tree-score}
\end{equation}
This signal is request-local and non-anticipating: it is built from the current
prompt and generated prefix only, not from an offline corpus or future target
tokens. The rank cap makes the guidance conservative. It can reorder plausible
draft candidates, but it cannot promote a very low-rank token solely because it
matches a surface pattern. The prior estimates local branch consistency at
inference time and guides the allocation of nodes within the candidate tree.
Two candidate branches may receive comparable draft marginal scores, but the
branch that continues a local pattern in the current request obtains a larger
path bonus and is more likely to occupy the fixed tree budget. The guidance
therefore changes node allocation, not the target verification rule.
Figure~\ref{fig:path-guidance} illustrates this bounded re-ranking effect.

A best-first heap prioritizes exposed prefixes by Eq.~(\ref{eq:path-tree-score}).
Candidates retain their original draft-probability order at each depth.
Selecting a prefix adds its final token under its selected parent, then exposes
the next draft-ranked sibling and the highest-draft-probability child, when
available. Selection stops at $N$ nodes or an empty heap, preserving prefix
closure. The branch-specific score ranks only exposed candidates; this
heuristic does not enumerate the globally highest-scoring $N$ prefixes.
Appendix~\ref{app:path-allocation} gives the candidate pool and expansion rules.
A later sibling with a higher adjusted score can remain unexposed when the
budget is exhausted. Appendix~\ref{app:exposure-revision} measures this trade-off.

The budget $N$ controls speculative allocation per request: larger trees
explore more alternatives at higher target-side cost. \method{} aims to obtain
more target-supported committed tokens from this allocation without making
construction a bottleneck.

\subsection{One-Pass Tree Verification}

\method{} flattens the root and selected tree nodes into one target input. A
node at depth $d$ receives the position corresponding to the $d$-th speculative
step after the root. We build a visibility matrix
\begin{equation}
    V_{ij}=1
    \quad\mbox{iff node } j \mbox{ is node } i \mbox{ or an ancestor of } i,
\end{equation}
and convert it into an attention mask. Each tree node can attend to the
verified prefix and to its own ancestors, but not to other branches. The target
model therefore scores all selected branches in one forward pass.

After the target pass, the verifier follows the target posterior through the
tree. At temperature 0.0, the posterior token at a node is the target argmax. At
temperature 1.0, we sample this posterior token from the target logits with the
same decoding temperature. The exact walk and the recovery gate are both
conditioned on this target posterior token. If it exists among the node's
children, the corresponding child is accepted and the walk continues. If it does
not exist, exact matching stops and recovery is considered.

Let $\pi_i$ contain the root and the path through current node $i$. Its logits
$\ell_i$ represent $M(\cdot\mid x_{1:t},\pi_i)$ and are used to choose a child.
After accepting or recovering child $u$, traversal moves to $u$ and uses
$\ell_u$, already conditioned on the path including $u$. Multiple recoveries
may occur in one round. At a leaf or failed recovery, the final target token
is selected from the current node's logits and carried to the next round;
a stop token terminates generation. Cache commit retains only the chosen path.
Correct conditioning after recovery does not make the recovery choice itself
distribution preserving.

\subsection{Recovery-Memory Initialization and Online Evolution}

The recovery rule needs a running estimate of which tree-local divergences recur.
We initialize the history counts in a single forward-only pass over a separate
calibration split, using tree-verification traces with fixed model weights and
without benchmark labels. During inference, each enabled update occurs after
the frequency check for the current mismatch. At a node where the target
selects token $v$, we rank the node's children
by target logit and record the top non-stop alternatives $u$ that are not equal
to $v$. The count $\mathcal{M}(u,v)$ is incremented for each recorded pair. If
the target token or child token is a stop token, the pair is skipped.

The update records only divergences exposed inside the tree verifier, rather
than arbitrary draft errors. Ranking by target logit further concentrates the
memory on children that the target considers plausible at the mismatch context.

Unlike linear correction, a tree mismatch exposes several siblings whose
membership depends on node allocation. ReTree therefore records only events
between the target posterior and siblings that consumed budget and were scored
at an actual tree stop. Recovery then selects one existing child, preserving a
single prefix-closed commit path for cache compaction.

When path guidance is enabled, the tree distribution changes slightly: some
locally coherent children become more likely to enter the fixed node budget. We
therefore initialize and update the recovery memory under the same active tree
construction used at inference. This keeps its statistics matched to the
candidate distribution that produced the tree children.

In the throughput experiments, \method{} initializes the prior and updates it
online. When updates are enabled, the frequency gate takes a snapshot of
$\mathcal{M}$ before recording the current mismatch. The current event therefore cannot make itself
immediately recoverable; it can only provide evidence for later mismatches.
This causal ordering allows the memory to adapt to the request stream without
using the outcome of the current recovery decision. A read-only snapshot also
supports fixed-history inference. History reuse depends on the token-ID mapping
and the decoder configuration that exposed the recorded siblings
(Appendix~\ref{app:history-revision}).

\subsection{Target-Gated Sibling Recovery}

At inference time, sibling recovery is invoked only after exact tree following fails.
Let $v$ be the target posterior token at the mismatch node, and let
$\ell(\cdot)$ be the target logit at that node. A child $u$ is recoverable only
if
\begin{equation}
    \begin{array}{c}
    \mathcal{M}(u,v)\geq \lambda,\qquad
    \ell(u)-\ell(v)\geq \log \rho,\\[1mm]
    u,v\notin\mathcal{S}_{\mathrm{stop}},
    \end{array}
    \label{eq:recovery}
\end{equation}
where $\lambda$ is the frequency threshold, $\rho$ is the target-support ratio,
and $\mathcal{S}_{\mathrm{stop}}$ is the stop-token set. Since both logits share
the same softmax denominator, the second condition is equivalent to
$p_M(u)/p_M(v)\geq\rho$ at the current node. At $T=1$, $v$ is sampled, so the
implied floor $\rho p_M(v)$ depends on the sampled reference. An optional
absolute threshold $p_M(u)\geq p_{\min}$ can additionally exclude low-support
replacements (Appendix~\ref{app:safeguards-revision}).
Candidate children are considered in target-logit order, and the first child
that satisfies all gates is accepted. No new node is added to the tree, and no
additional target pass is requested; recovery only changes whether a
target-scored sibling at the current node can be committed.

The rule is deliberately bounded. The frequency condition requires the
same child-target divergence to recur across previously observed contexts. The logit
condition requires the current target model to support the child at the
specific mismatch node. Thus recovery is checked by the target model rather
than accepted from draft-side confidence alone. This constraint limits
unsupported substitutions, although it does not restore distributional
equivalence. The stop-token condition blocks both directions of a
stop-token substitution, so recovery cannot convert a target stop decision into
a non-stop continuation or vice versa. Frequency is checked before the online
update, preventing the current mismatch from making itself immediately
recoverable. Nevertheless, accepting $u\neq v$ changes the target output and
does not preserve greedy equivalence or the target sampling distribution.
Recovery caps bound direct substitutions per round or request. A single
substitution can still alter later tokens. A syntax guard can skip substitutions
involving protected symbols, and disabling recovery retains exact target
verification with path-guided tree construction.

\subsection{Algorithm and Complexity}

Appendix Algorithm~\ref{alg:retree-recovery} summarizes one decoding round. The target
verifies at most $N+1$ current tokens, where $N$ is the non-root tree budget.
Path guidance changes only the best-first tree score. Recovery does not
request another target forward pass and does not add new tree nodes. Its
overhead is a small lookup in $\mathcal{M}$ and a logit-order scan over the
current node's children. Thus, the method changes tree allocation and the
acceptance rule under a fixed verification budget rather than increasing the
budget.

\section{Experiments}
\label{sec:experiments}

\subsection{Setup}

\textbf{Models and evaluations.}
We evaluate Qwen3-4B and Qwen3-8B \citep{qwen2025qwen3} with thinking
disabled on NVIDIA H100 GPUs. We use a draft block size of 16, a generation
limit of 2048 tokens, and temperatures $T=0$ and $T=1$. The main comparison
uses 16 non-root nodes. We also vary the tree budget over
$\{16,32,64,128,256\}$ on Qwen3-4B. The seven tasks cover mathematics
(GSM8K \citep{cobbe2021gsm8k}, MATH-500
\citep{hendrycks2021math,lightman2023verify}, AIME25 \citep{maa2025aime}),
code generation (HumanEval \citep{chen2021humaneval}, MBPP
\citep{austin2021mbpp}, LiveCodeBench (LCB) \citep{jain2024livecodebench}),
and dialogue (MT-Bench \citep{zheng2023mtbench}). We report decoding speedup
over autoregressive (AR) decoding and mean accepted length $\tau$, the number
of tokens committed per verification round, including recovered tokens.

\textbf{Calibration and implementation.}
DFlash, DDTree, and \method{} share the same target model and DFlash drafter.
DDTree and \method{} also share the inference backend. We initialize the
recovery history in one forward-only pass over calibration data disjoint
from evaluation. Appendix B.1 lists the sources, including
CNN/DailyMail~\citep{hermann2015cnn}, sample counts, and path-guidance
parameters. Unless otherwise stated, both model sizes use
$(\rho,\lambda)=(0.01,6)$ for speed and quality evaluations, with top-8
filtering for recording and recovery. In the seven-task benchmark and budget
sweep, each dataset run reloads the calibrated history and processes requests
in a fixed order. Online updates follow the current frequency check and use
no benchmark labels. The Qwen3-8B serving experiments use a frozen history.
Appendix~\ref{app:quality-accounting} details the quality protocols, and
Appendix~\ref{app:history-revision} reports history construction time, memory
use, and loading costs.

\textbf{Latency accounting.}
Decoding time excludes prompt prefill and the initial draft but includes
all verification and commit steps and subsequent drafts, as in the
\href{https://github.com/z-lab/dflash/blob/5034c8bd2959e18a31eba2e6f61d80bd1050f046/benchmark.py}{DFlash benchmark}~\citep{chen2026dflash}. For request $i$ and decoder $m$,
let $t_{m,i}$ denote decoding time per generated token. Task speedup is
$\operatorname{mean}_i t_{\mathrm{AR},i}/\operatorname{mean}_i t_{m,i}$,
with AR measured at block size 1 in the same harness.
Pre-verification latency $L_{\mathrm{pre}}$ includes drafting, path lookup,
heap construction, and tree compilation. After target verification, we
time tree traversal, recovery, online history updates, and cache commit.
We exclude one-time calibration. End-to-end throughput counts output tokens
per second over the full workload, including prefill and the initial draft.

\textbf{Baselines.}
Table~\ref{tab:main} compares EAGLE-3 (16 candidates), DFlash, DDTree,
and \method{}. DDTree provides the same-budget tree baseline throughout
the sweep. We include DominoTree \citep{lin2026dominotree} because its
branch-conditioned scoring lets us test whether longer accepted paths
offset the cost of constructing larger trees.

\subsection{Main Results}

\begin{table}[!t]
\centering
\caption{Decoding speedup over autoregressive (AR) decoding and mean accepted
length $\tau$, reported as speedup/$\tau$, on seven tasks for Qwen3-4B and
Qwen3-8B. Each task has equal weight. Bold marks the best value per metric.}
\label{tab:main}

\fontsize{10}{12}\selectfont
\setlength{\tabcolsep}{1.0pt}
\begin{tabular*}{\linewidth}{@{\extracolsep{\fill}}l*{8}{c}@{}}
\toprule
\multicolumn{9}{l}{Qwen3-4B, temperature $=0.0$} \\
Method & GSM8K & MATH-500 & AIME25 & HumanEval & MBPP & LCB & MT-Bench & Avg. \\
\midrule
EAGLE-3 & 2.24/3.32 & 2.10/3.11 & 2.08/3.10 & 2.09/3.09 & 2.02/2.99 & 1.95/2.93 & 1.95/2.94 & 2.06/3.07 \\
DFlash & 4.80/6.53 & 5.70/7.84 & 5.31/7.27 & 4.86/6.64 & 4.45/6.09 & 5.05/7.09 & 2.61/4.35 & 4.68/6.54 \\
DDTree & 5.02/7.45 & 5.68/8.55 & 5.11/7.65 & 5.08/7.54 & 4.66/6.96 & 5.16/7.91 & 2.98/5.13 & 4.81/7.31 \\
\method{} & \textbf{5.55}/\textbf{8.37} & \textbf{6.35}/\textbf{9.73} & \textbf{5.82}/\textbf{8.99} & \textbf{5.68}/\textbf{8.60} & \textbf{5.05}/\textbf{7.65} & \textbf{5.55}/\textbf{8.80} & \textbf{3.19}/\textbf{5.64} & \textbf{5.31}/\textbf{8.25} \\
\midrule
\multicolumn{9}{l}{Qwen3-8B, temperature $=0.0$} \\
Method & GSM8K & MATH-500 & AIME25 & HumanEval & MBPP & LCB & MT-Bench & Avg. \\
\midrule
EAGLE-3 & 2.21/3.27 & 2.09/3.10 & 2.07/3.07 & 2.17/3.21 & 1.93/2.86 & 1.80/2.95 & 1.82/2.75 & 2.01/3.03 \\
DFlash & 4.80/6.54 & 5.69/7.87 & 5.25/7.08 & 4.80/6.50 & 4.33/5.95 & 5.15/7.27 & 2.52/4.24 & 4.65/6.49 \\
DDTree & 4.87/7.36 & 5.53/8.62 & 4.84/7.86 & 4.99/7.53 & 4.43/6.74 & 4.94/7.87 & 2.84/5.09 & 4.63/7.30 \\
\method{} & \textbf{5.40}/\textbf{8.28} & \textbf{6.11}/\textbf{9.64} & \textbf{5.37}/\textbf{9.04} & \textbf{5.38}/\textbf{8.31} & \textbf{4.87}/\textbf{7.51} & \textbf{5.25}/\textbf{8.65} & \textbf{3.07}/\textbf{5.65} & \textbf{5.06}/\textbf{8.16} \\
\midrule
\multicolumn{9}{l}{Qwen3-4B, temperature $=1.0$} \\
Method & GSM8K & MATH-500 & AIME25 & HumanEval & MBPP & LCB & MT-Bench & Avg. \\
\midrule
EAGLE-3 & 2.18/3.26 & 2.00/3.00 & 1.86/2.80 & 2.02/3.04 & 1.97/2.95 & 1.87/2.83 & 1.90/2.91 & 1.97/2.97 \\
DFlash & 4.39/6.00 & 4.75/6.67 & 3.45/4.92 & 4.41/6.04 & 4.11/5.66 & 4.57/6.50 & 2.44/4.07 & 4.02/5.69 \\
DDTree & 4.67/6.95 & 4.98/7.55 & 3.90/5.94 & 4.76/7.03 & 4.37/6.53 & 4.77/7.35 & 2.83/4.86 & 4.33/6.60 \\
\method{} & \textbf{5.29}/\textbf{7.97} & \textbf{5.83}/\textbf{9.03} & \textbf{4.89}/\textbf{7.73} & \textbf{5.44}/\textbf{8.19} & \textbf{4.95}/\textbf{7.54} & \textbf{5.26}/\textbf{8.32} & \textbf{3.07}/\textbf{5.46} & \textbf{4.96}/\textbf{7.75} \\
\midrule
\multicolumn{9}{l}{Qwen3-8B, temperature $=1.0$} \\
Method & GSM8K & MATH-500 & AIME25 & HumanEval & MBPP & LCB & MT-Bench & Avg. \\
\midrule
EAGLE-3 & 2.18/3.26 & 1.96/3.00 & 1.86/2.80 & 2.05/3.09 & 1.97/2.95 & 1.90/2.93 & 1.91/2.91 & 1.98/2.99 \\
DFlash & 4.35/5.98 & 4.51/6.40 & 3.30/4.73 & 4.01/5.52 & 3.75/5.21 & 4.60/6.69 & 2.25/3.80 & 3.82/5.48 \\
DDTree & 4.49/6.83 & 4.62/7.32 & 3.50/5.79 & 4.36/6.58 & 4.06/6.17 & 4.81/7.68 & 2.54/4.54 & 4.05/6.42 \\
\method{} & \textbf{5.15}/\textbf{7.93} & \textbf{5.58}/\textbf{8.89} & \textbf{4.39}/\textbf{7.55} & \textbf{4.94}/\textbf{7.59} & \textbf{4.56}/\textbf{7.04} & \textbf{5.05}/\textbf{8.28} & \textbf{2.76}/\textbf{5.10} & \textbf{4.63}/\textbf{7.49} \\
\bottomrule
\end{tabular*}
\end{table}

With 16 nodes, \method{} outperforms DDTree on all seven tasks at both
temperatures (Table~\ref{tab:main}). At $T=0$, mean speedup rises by 10.5\%
on Qwen3-4B and 9.3\% on Qwen3-8B. Mean accepted length increases by
12.9\% and 11.8\%, respectively.

At $T=0$, MATH-500 and AIME25 show the largest absolute gains in accepted
length on Qwen3-4B. Under stochastic decoding ($T=1$), both models see
larger average gains. Speedup improves by 14.5\% on Qwen3-4B and 14.3\%
on Qwen3-8B, and accepted length increases by 17.4\% and 16.6\%, respectively.

\begin{figure}[!htbp]
\centering
\includegraphics[width=\linewidth]{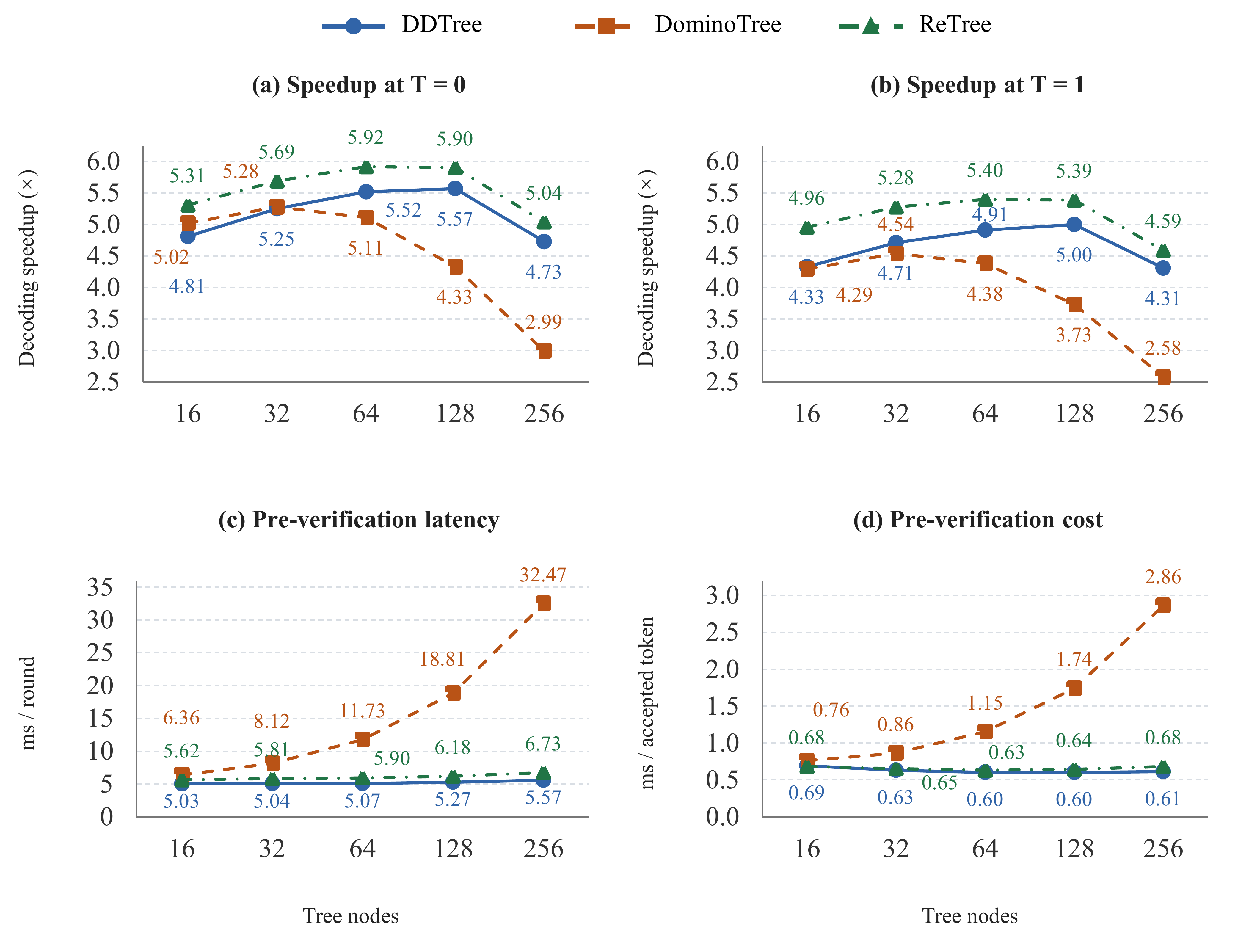}
\caption{Qwen3-4B budget sweep. (a,b) Decoding speedup at $T=0$ and $T=1$.
(c) Pre-verification latency per round at $T=0$.
(d) Pre-verification latency divided by the mean accepted length at $T=0$. OpenAI Codex assisted with formatting the budget-sweep chart.}
\label{fig:domino-budget}
\end{figure}

\paragraph{Scaling with the Tree Budget}
On Qwen3-4B, DominoTree achieves the longest mean accepted length in
eight of ten budget--temperature settings (Appendix
Table~\ref{tab:domino-budget-full}). Yet \method{} decodes faster than
both DominoTree and DDTree at every tested budget and temperature
(Figure~\ref{fig:domino-budget}).

The speedup advantage over DominoTree grows with the tree budget.
At $T=0$, \method{} and DominoTree reach $5.31\times$ and $5.02\times$
at 16 nodes. At 256 nodes, \method{} reaches $5.04\times$, 68.6\% above
DominoTree's $2.99\times$, while DDTree reaches $4.73\times$. At $T=1$
and 256 nodes, the corresponding speedups are $4.59\times$ for \method{},
$2.58\times$ for DominoTree, and $4.31\times$ for DDTree.

Tree preparation explains most of the widening gap. At 256 nodes and $T=0$,
DominoTree commits 11.34 tokens per round compared with 9.90 for \method{},
but spends 32.47 versus 6.73~ms on drafting and tree preparation.
The cost per committed token ($L_{\mathrm{pre}}/\tau$) is 2.86 versus
0.68~ms. For \method{}, it stays within 0.63--0.68~ms at $T=0$ and
0.71--0.79~ms at $T=1$ across budgets.

Target-forward times are similar, and recovery accounts for 0.12--0.17~ms
per round (Appendix Table~\ref{tab:round-latency-full}). At $T=0$, a full
\method{} round takes 1.2\% longer than DominoTree's at 16 nodes but 42.9\%
less time at 256 nodes. Adding sibling recovery to DominoTree also improves
its speedup (Appendix Table~\ref{tab:domino-recovery-compat}).

\paragraph{Cross-Model and Serving Results}
With a separately calibrated history for Llama-3.1-8B-Instruct, \method{}
raises batch-1 throughput from 280 to 296 tokens/s over DDTree
(Table~\ref{tab:serving-summary}). On Qwen3-8B, gains range from
4.03\% to 10.00\% at fixed batch sizes of 1--8 and from 2.76\% to
5.31\% at concurrency 4 and 8. Time per output token falls, while time to
first token rises slightly. Appendix~\ref{app:serving-revision} reports
latency, memory use, and quality.

\begin{table}[!htbp]
\centering
\caption{Cross-model and serving throughput on H100. $B$ is the fixed batch
size and $C$ is the maximum number of requests in flight. Throughput is
aggregated over the workload.}
\label{tab:serving-summary}
\small
\begin{tabular*}{\linewidth}{@{\extracolsep{\fill}}llrrr@{}}
\toprule
Target & Load & DDTree (tok/s) & \method{} (tok/s) & Gain \\
\midrule
Qwen3-8B & $B=1$ & 310 & 341 & $+10.00\%$ \\
         & $B=4$ & 1,045 & 1,110 & $+6.22\%$ \\
         & $B=8$ & 1,810 & 1,883 & $+4.03\%$ \\
         & $C=4$ & 980 & 1,032 & $+5.31\%$ \\
         & $C=8$ & 1,594 & 1,638 & $+2.76\%$ \\
Llama-3.1-8B-Instruct & $B=1$ & 280 & 296 & $+5.71\%$ \\
\bottomrule
\end{tabular*}
\end{table}
\subsection{Task Quality}
\label{sec:task-quality}

At $T=0$, Table~\ref{tab:accuracy} compares DDTree with full \method{} on
the 400-problem MATH-500 holdout, HumanEval base pass@1, and MT-Bench with a
common judge. \method{} uses the same online history update rule as in the
speed experiments. Table~\ref{tab:heldout-controls} compares relaxed
verifiers on the same Qwen3-8B math holdout with their calibrated histories
held fixed. \method{} solves 305 problems, compared with 292 for the
CSD-style control and 297 for the MARS-style control. The difference
versus MARS-style is $+2.00$ percentage points (95\% paired interval
$[-1.00,+5.00]$).

At $T=1$, Table~\ref{tab:stochastic-summary} reports the primary Qwen3-8B math
comparison on the same 400 held-out problems with three sampling seeds. DDTree and \method{} answer 899 and 893 of
1,200 problem--seed pairs correctly, respectively ($-0.50$ percentage points,
paired 95\% interval $[-1.67,+0.67]$). Raising $\rho$ from 0.01 to 0.10
reduces the end-to-end throughput gain from 13.08\% to 3.23\% and narrows the
accuracy point difference to $-0.08$ points. Appendix~\ref{app:stochastic-revision}
gives the split protocol, per-seed outcomes, and threshold sweep.
On HumanEval at $T=1$, online \method{} scores 2.03 points above DDTree.
The earlier full-set math result ($-0.53$ points) includes the 100 selection
problems and is reported separately in Appendix~\ref{app:quality-accounting}.
On a fixed 200-prompt IFEval subset \citep{zhou2023ifeval}, frozen \method{}
passes 149 prompts in each tested order and online \method{} passes 148--150
(Appendix~\ref{app:history-revision}).

Overall, \method{} maintains task scores close to DDTree's in the evaluated
16-node settings. Under greedy decoding, HumanEval pass@1 differs by at most
0.61 percentage points and MT-Bench scores differ by at most 0.065 points.
On the MATH-500 holdout, the accuracy difference is $-0.25$ points for
Qwen3-4B and $+2.00$ points for Qwen3-8B.

\begin{table}[!htbp]
\centering
\caption{Task quality at $T=0$ with a 16-node budget and online history
updates for \method{}. $\Delta$ is full \method{} minus DDTree, in percentage
points for accuracy and pass@1 and score units for MT-Bench. Brackets,
where shown, give paired bootstrap 95\% intervals.}
\label{tab:accuracy}
\fontsize{10}{12}\selectfont
\setlength{\tabcolsep}{4pt}
\begin{tabular*}{\linewidth}{@{\extracolsep{\fill}}llccc@{}}
\toprule
Task & Target & DDTree & Full \method{} & $\Delta$ [95\% CI] \\
\midrule
MATH-500 & Qwen3-4B & 300/400 (75.00\%) & 299/400 (74.75\%) & $-0.25$ \\
         & Qwen3-8B & 300/400 (75.00\%) & 308/400 (77.00\%) & $+2.00$ \\
HumanEval (base) & Qwen3-4B & 143/164 (87.20\%) & 144/164 (87.80\%) & $+0.61$ [$-3.05$, $+4.88$] \\
                 & Qwen3-8B & 142/164 (86.59\%) & 141/164 (85.98\%) & $-0.61$ [$-4.27$, $+3.05$] \\
MT-Bench (local judge) & Qwen3-4B & 7.639 & 7.574 & $-0.065$ [$-0.211$, $+0.088$] \\
                       & Qwen3-8B & 7.822 & 7.828 & $+0.006$ [$-0.143$, $+0.153$] \\
\bottomrule
\end{tabular*}
\end{table}

\begin{table}[!htbp]
\centering
\caption{Paired task accuracy on the 400-problem MATH-500 holdout with
Qwen3-8B at $T=0$. Tree verifiers use 16 non-root nodes. \method{} and the
CSD-style control use fixed calibrated history tables. $\Delta$ is full
\method{} minus the row method, in percentage points.}
\label{tab:heldout-controls}
\small
\begin{tabular*}{\linewidth}{@{\extracolsep{\fill}}lccr@{}}
\toprule
Method & Correct & Accuracy & $\Delta$ [95\% paired CI] \\
\midrule
DDTree & 300/400 & 75.00\% & $+1.25$ [$-1.50$, $+4.00$] \\
DFlash + CSD-style & 292/400 & 73.00\% & $+3.25$ [$+0.25$, $+6.25$] \\
DDTree + MARS-style & 297/400 & 74.25\% & $+2.00$ [$-1.00$, $+5.00$] \\
Full \method{} & 305/400 & 76.25\% & --- \\
\bottomrule
\end{tabular*}
\end{table}

\begin{table}[!htbp]
\centering
\caption{Accuracy and end-to-end throughput on the independent MATH-500
holdout at $T=1$ with Qwen3-8B, 400 problems, and three seeds.
All runs use 16 non-root nodes. Accuracy differences and throughput gains
are relative to the shared DDTree baseline.}
\label{tab:stochastic-summary}
\small
\setlength{\tabcolsep}{4pt}
\begin{tabular*}{\linewidth}{@{\extracolsep{\fill}}lcrrr@{}}
\toprule
Setting & Accuracy & $\Delta$ (pp) [95\% CI] & E2E tok/s & Gain \\
\midrule
DDTree & 74.92\% & --- & 300.00 & --- \\
\addlinespace
\multicolumn{5}{@{}l}{\textit{Online history, relative support sweep}} \\
\method{} ($\rho=0.01$) & 74.42\% & $-0.50$ [$-1.67$, $+0.67$] & 339.23 & $+13.08\%$ \\
\method{} ($\rho=0.05$) & 74.75\% & $-0.17$ [$-1.17$, $+0.83$] & 321.00 & $+7.00\%$ \\
\method{} ($\rho=0.10$) & 74.83\% & $-0.08$ [$-0.92$, $+0.75$] & 309.68 & $+3.23\%$ \\
\addlinespace
\multicolumn{5}{@{}l}{\textit{Frozen history, recovery caps ($\rho=0.01$)}} \\
\method{} (uncapped) & 74.50\% & $-0.42$ & 338.00 & $+12.67\%$ \\
One recovery per round & 74.75\% & $-0.17$ & 331.20 & $+10.40\%$ \\
12 recoveries per request & 74.83\% & $-0.08$ & 324.60 & $+8.20\%$ \\
\bottomrule
\end{tabular*}
\end{table}

\subsection{Ablation Study}

Table~\ref{tab:ablation} separates the two components. At 16 nodes, Recovery
raises speedup from 4.81$\times$ to 5.04$\times$, a gain of
0.23$\times$. Path alone adds 0.08--0.15 committed tokens across budgets,
but does not improve speed over Base. Full \method{} yields the largest
committed length and exceeds Recovery-only speedup at each tested
budget. Additional controlled
timings of path guidance and branch continuation are reported with their own
settings in Appendices~\ref{app:path-timing} and~\ref{app:mechanism-controls}.
With frozen history on the stochastic math holdout, allowing one recovery per
round retains a 10.40\% throughput gain over DDTree
(Table~\ref{tab:stochastic-summary}). Syntax protection raises
JSON task success from 535 to 553 of 600 evaluations, compared with 555 for
DDTree. Appendix~\ref{app:safeguards-revision} reports the caps, probability
floors, and task-specific checks.

\begin{table}[!htbp]
\centering
\caption{Factorial Qwen3-4B ablation at temperature 0.0.
Each cell reports speedup/$\tau$, averaged over GSM8K, MATH-500, AIME25,
HumanEval, MBPP, LCB, and MT-Bench. Recovery uses the heap tree without path
guidance; ReTree enables both modules. Boldface marks the best speedup and
accepted length at each budget.}
\label{tab:ablation}
\small
\renewcommand{\arraystretch}{1.08}
\begin{tabular*}{\columnwidth}{@{\extracolsep{\fill}}rcccc@{}}
\toprule
TB & Base & Recovery & Path & \method{} \\
\midrule
16 & 4.81/7.31 & 5.04/7.68 & 4.81/7.46 & \textbf{5.31}/\textbf{8.25} \\
32 & 5.25/7.99 & 5.38/8.22 & 5.19/8.09 & \textbf{5.69}/\textbf{8.90} \\
64 & 5.52/8.41 & 5.64/8.61 & 5.45/8.53 & \textbf{5.92}/\textbf{9.30} \\
128 & 5.57/8.79 & 5.69/8.99 & 5.44/8.89 & \textbf{5.90}/\textbf{9.62} \\
256 & 4.73/9.06 & 4.93/9.29 & 4.67/9.14 & \textbf{5.04}/\textbf{9.90} \\
\bottomrule
\end{tabular*}
\end{table}

\subsection{Recovery and Budget Behavior}

In the measured budget sweep, the committed-length gain over Base decreases
from 0.94 accepted tokens at 16 nodes to 0.84 at 256.
Recovered-token counts fall from 5418 to
3188 on the logged five-task subset. Counts also depend
on generated lengths, so this decrease alone does not establish a lower
per-token recovery probability. The gain in accepted length at a fixed node
budget is useful when tree nodes compete for batching capacity
\citep{kwon2023vllm,zheng2024sglang}.

\FloatBarrier
\section{Conclusion}

\method{} improves decoding speedup and mean accepted length for LLM inference
by guiding candidate allocation and reusing target-scored branches after a
verification mismatch. With 16 nodes,
its seven-task averages exceed DDTree's by 9.3--10.5\% in speedup and
11.8--12.9\% in accepted length at $T=0$, and by 14.3--14.5\% and
16.6--17.4\% at $T=1$. In the Qwen3-4B sweep, the speedup margin over
DominoTree is clearest at large budgets, where \method{} keeps the
pre-verification cost per committed token stable. At the 16-node quality
operating point, \method{} maintains task scores close to DDTree's across
the reported math, code, and chat evaluations.

\paragraph{Limitations}
Recovery changes the target distribution, and a cap on direct substitutions
cannot bound all downstream changes in a sequence. Task-quality evaluations
use a 16-node budget, and the stochastic recovery study covers Qwen3-8B.
The Llama and serving results extend the evaluation to a second model family
and controlled loads on H100. Broader transfer across model configurations
and serving systems remains open. The history table depends on the target,
drafter, tokenizer, stop policy, and tree allocator.

\paragraph{Distributed Inference}
Chen et al.\ \citep{chen2022softwareoffloading} jointly optimize dynamic task
software caching and computation offloading. This motivates studying ReTree
alongside edge request routing, where workers maintain recovery histories
for compatible model and drafter configurations. Such an evaluation would
account for network transfer, queueing, and recovery-history management.

\section*{CRediT authorship contribution statement}
\textbf{Yongji Long} --- Conceptualization, Methodology, Software,
Investigation, Formal analysis, Visualization, Writing -- original draft,
Writing -- review \& editing.
\textbf{Jintao Li} --- Methodology, Validation, Writing -- review \& editing.
\textbf{Hanlin Xu} --- Methodology, Validation, Software.
\textbf{Shijun Liang} --- Formal analysis, Writing -- review \& editing.
\textbf{Yaojie Zhang} --- Data curation, Investigation.
\textbf{Chengjun Zhan} --- Software, Validation.
\textbf{Fengyu Sun} --- Supervision, Writing -- review \& editing.
\textbf{Yun Li} --- Supervision, Writing -- review \& editing.

\paragraph*{Funding}
Supported by the National Natural Science Foundation of China
(Grant No. W2431044).

\section*{Declaration of generative AI use}
Generative AI tools were used to assist with manuscript writing and polishing,
literature retrieval and discovery, and research ideation. OpenAI Codex
assisted with manuscript editing and visual refinement of figures. All
AI-assisted content was reviewed, verified, and revised by the authors, who take full
responsibility for the final manuscript and its contents.

\FloatBarrier
\phantomsection
\addcontentsline{toc}{section}{References}
\bibliographystyle{elsarticle-num}
\bibliography{references}

\begin{thebibliography}{10}
\expandafter\ifx\csname url\endcsname\relax
  \def\url#1{\texttt{#1}}\fi
\expandafter\ifx\csname urlprefix\endcsname\relax\def\urlprefix{URL }\fi
\expandafter\ifx\csname href\endcsname\relax
  \def\href#1#2{#2} \def\path#1{#1}\fi

\bibitem{stern2018blockwise}
M.~Stern, N.~Shazeer, J.~Uszkoreit, Blockwise parallel decoding for deep
  autoregressive models, in: Advances in Neural Information Processing Systems,
  2018.

\bibitem{leviathan2023speculative}
Y.~Leviathan, M.~Kalman, Y.~Matias, Fast inference from transformers via
  speculative decoding, in: Proceedings of the 40th International Conference on
  Machine Learning, Vol. 202 of Proceedings of Machine Learning Research, PMLR,
  2023, pp. 19274--19286.

\bibitem{chen2023speculative}
C.~Chen, S.~Borgeaud, G.~Irving, J.-B. Lespiau, L.~Sifre, J.~Jumper,
  Accelerating large language model decoding with speculative sampling, arXiv
  preprint (2023).
\newblock \href {https://doi.org/10.48550/arxiv.2302.01318}
  {\path{doi:10.48550/arxiv.2302.01318}}.

\bibitem{miao2024specinfer}
X.~Miao, G.~Oliaro, Z.~Zhang, X.~Cheng, Z.~Wang, Z.~Zhang, R.~Y.~Y. Wong,
  A.~Zhu, L.~Yang, X.~Shi, C.~Shi, Z.~Chen, D.~Arfeen, R.~Abhyankar, Z.~Jia,
  {SpecInfer}: Accelerating large language model serving with tree-based
  speculative inference and verification, in: Proceedings of the 29th ACM
  International Conference on Architectural Support for Programming Languages
  and Operating Systems, Volume 3, ACM, 2024, pp. 932--949.
\newblock \href {https://doi.org/10.1145/3620666.3651335}
  {\path{doi:10.1145/3620666.3651335}}.

\bibitem{cai2024medusa}
T.~Cai, Y.~Li, Z.~Geng, H.~Peng, J.~D. Lee, D.~Chen, T.~Dao, Medusa: Simple
  {LLM} inference acceleration framework with multiple decoding heads, in:
  Proceedings of the 41st International Conference on Machine Learning, 2024,
  pp. 5209--5235.

\bibitem{li2024eagle2}
Y.~Li, F.~Wei, C.~Zhang, H.~Zhang, {EAGLE-2}: Faster inference of language
  models with dynamic draft trees, in: Proceedings of the 2024 Conference on
  Empirical Methods in Natural Language Processing, Association for
  Computational Linguistics, 2024, pp. 7421--7432.

\bibitem{chen2024sequoia}
Z.~Chen, A.~May, R.~Svirschevski, Y.~Huang, M.~Ryabinin, Z.~Jia, B.~Chen,
  Sequoia: Scalable, robust, and hardware-aware speculative decoding, arXiv
  preprint (2024).
\newblock \href {https://doi.org/10.48550/arxiv.2402.12374}
  {\path{doi:10.48550/arxiv.2402.12374}}.

\bibitem{li2024eagle}
Y.~Li, F.~Wei, C.~Zhang, H.~Zhang, {EAGLE}: Speculative sampling requires
  rethinking feature uncertainty, in: Proceedings of the 41st International
  Conference on Machine Learning, 2024, pp. 28935--28948.

\bibitem{li2025eagle3}
Y.~Li, F.~Wei, C.~Zhang, H.~Zhang, {EAGLE-3}: Scaling up inference acceleration
  of large language models via training-time test, in: Advances in Neural
  Information Processing Systems, 2025.

\bibitem{chen2026dflash}
J.~Chen, Y.~Liang, Z.~Liu, {DFlash}: Block diffusion for flash speculative
  decoding, arXiv preprint (2026).
\newblock \href {https://doi.org/10.48550/arxiv.2602.06036}
  {\path{doi:10.48550/arxiv.2602.06036}}.

\bibitem{huang2026domino}
J.~Huang, Y.~Zhang, Q.~Zhang, H.~Lin, H.~Xu, L.~Zhang, Domino: Decoupling
  causal modeling from autoregressive drafting in speculative decoding, arXiv
  preprint (2026).
\newblock \href {https://doi.org/10.48550/arxiv.2605.29707}
  {\path{doi:10.48550/arxiv.2605.29707}}.

\bibitem{cheng2026dspark}
X.~Cheng, X.~Yu, C.~Shao, J.~Li, Y.~Xiong, Y.~Qian, J.~Zhu, S.~Ma, X.~Zhang,
  J.~Ye, Q.~Chen, C.~Deng, J.~Yu, D.~Dai, Z.~Zhang, Y.~Wei, Y.~Tan, W.~Yang,
  R.~Xu, Y.~Wu, Z.~Xu, X.~Wang, M.~Chen, R.~Tian, X.~Bi, Z.~Hao, S.~Chen,
  H.~Cao, W.~Zhang, A.~Xu, H.~Zhang, D.~Zhao, W.~Liang, {DSpark}:
  Confidence-scheduled speculative decoding with semi-autoregressive
  generation, arXiv preprint (2026).
\newblock \href {https://doi.org/10.48550/arxiv.2607.05147}
  {\path{doi:10.48550/arxiv.2607.05147}}.

\bibitem{hu2026jetspec}
L.~Hu, Z.~Feng, Y.~Wu, H.~Yuan, Y.~Zhao, Y.-Y. Qian, B.~Wang, P.~Zhao,
  D.~Jiang, Y.~Zhu, T.~Rosing, H.~Zhang, {JetSpec}: Breaking the scaling
  ceiling of speculative decoding with parallel tree drafting, arXiv preprint
  (2026).
\newblock \href {https://doi.org/10.48550/arxiv.2606.18394}
  {\path{doi:10.48550/arxiv.2606.18394}}.

\bibitem{lin2026dominotree}
S.~S. Lin, J.-S.~R. Jang, {DominoTree}: Conditional tree-structured drafting
  with {Domino} for speculative decoding, arXiv preprint (2026).
\newblock \href {https://doi.org/10.48550/arxiv.2607.08642}
  {\path{doi:10.48550/arxiv.2607.08642}}.

\bibitem{ringel2026ddtree}
L.~Ringel, Y.~Romano, Accelerating speculative decoding with block diffusion
  draft trees, arXiv preprint (2026).
\newblock \href {https://doi.org/10.48550/arxiv.2604.12989}
  {\path{doi:10.48550/arxiv.2604.12989}}.

\bibitem{kwon2023vllm}
W.~Kwon, Z.~Li, S.~Zhuang, Y.~Sheng, L.~Zheng, C.~H. Yu, J.~E. Gonzalez,
  H.~Zhang, I.~Stoica, Efficient memory management for large language model
  serving with {PagedAttention}, in: Proceedings of the ACM SIGOPS 29th
  Symposium on Operating Systems Principles, 2023.

\bibitem{zheng2024sglang}
L.~Zheng, L.~Yin, Z.~Xie, C.~Sun, J.~Huang, C.~H. Yu, S.~Cao, C.~Kozyrakis,
  I.~Stoica, J.~E. Gonzalez, C.~Barrett, Y.~Sheng, {SGLang}: Efficient
  execution of structured language model programs, in: Advances in Neural
  Information Processing Systems, 2024.

\bibitem{sun2023spectr}
Z.~Sun, A.~T. Suresh, J.~H. Ro, A.~Beirami, H.~Jain, F.~Yu, {SpecTr}: Fast
  speculative decoding via optimal transport, in: Advances in Neural
  Information Processing Systems, 2023.

\bibitem{zhou2024distillspec}
Y.~Zhou, K.~Lyu, A.~S. Rawat, A.~K. Menon, A.~Rostamizadeh, S.~Kumar, J.-F.
  Kagy, R.~Agarwal, {DistillSpec}: Improving speculative decoding via knowledge
  distillation, in: International Conference on Learning Representations, 2024.

\bibitem{liu2023online}
X.~Liu, L.~Hu, P.~Bailis, A.~Cheung, Z.~Deng, I.~Stoica, H.~Zhang, Online
  speculative decoding, arXiv preprint (2023).
\newblock \href {https://doi.org/10.48550/arxiv.2310.07177}
  {\path{doi:10.48550/arxiv.2310.07177}}.

\bibitem{he2024rest}
Z.~He, Z.~Zhong, T.~Cai, J.~D. Lee, D.~He, {REST}: Retrieval-based speculative
  decoding, in: Proceedings of the 2024 Conference of the North American
  Chapter of the Association for Computational Linguistics: Human Language
  Technologies (Volume 1: Long Papers), Association for Computational
  Linguistics, 2024, pp. 1582--1595.

\bibitem{ankner2024hydra}
Z.~Ankner, R.~Parthasarathy, A.~Nrusimha, C.~Rinard, J.~Ragan-Kelley,
  W.~Brandon, {Hydra}: Sequentially-dependent draft heads for medusa decoding,
  arXiv preprint (2024).
\newblock \href {https://doi.org/10.48550/arxiv.2402.05109}
  {\path{doi:10.48550/arxiv.2402.05109}}.

\bibitem{elhoushi2024layerskip}
M.~Elhoushi, A.~Shrivastava, D.~Liskovich, B.~Hosmer, B.~Wasti, L.~Lai,
  A.~Mahmoud, B.~Acun, S.~Agarwal, A.~Roman, A.~A. Aly, B.~Chen, C.-J. Wu,
  {LayerSkip}: Enabling early exit inference and self-speculative decoding, in:
  Proceedings of the 62nd Annual Meeting of the Association for Computational
  Linguistics (Volume 1: Long Papers), Association for Computational
  Linguistics, 2024, pp. 12622--12642.

\bibitem{liu2024kangaroo}
F.~Liu, Y.~Tang, Z.~Liu, Y.~Ni, D.~Tang, K.~Han, Y.~Wang, Kangaroo: Lossless
  self-speculative decoding for accelerating {LLM}s via double early exiting,
  in: Advances in Neural Information Processing Systems, 2024.

\bibitem{lou2023sedd}
A.~Lou, C.~Meng, S.~Ermon, Discrete diffusion modeling by estimating the ratios
  of the data distribution, in: Proceedings of the 41st International
  Conference on Machine Learning, 2024.

\bibitem{nie2025llada}
S.~Nie, F.~Zhu, Z.~You, X.~Zhang, J.~Ou, J.~Hu, J.~Zhou, Y.~Lin, J.-R. Wen,
  C.~Li, Large language diffusion models, arXiv preprint (2025).
\newblock \href {https://doi.org/10.48550/arxiv.2502.09992}
  {\path{doi:10.48550/arxiv.2502.09992}}.

\bibitem{arriola2025blockdiffusion}
M.~Arriola, A.~K. Gokaslan, J.~T. Chiu, Z.~Yang, Z.~Qi, J.~Han, S.~S. Sahoo,
  V.~Kuleshov, Block diffusion: Interpolating between autoregressive and
  diffusion language models, in: International Conference on Learning
  Representations, 2025.

\bibitem{liu2026dart}
F.~Liu, X.~Li, K.~Zhao, Y.~Gao, Z.~Zhou, Z.~Zhang, Z.~Wang, W.~Dou, S.~Zhong,
  C.~Tian, {DART}: Diffusion-inspired speculative decoding for fast {LLM}
  inference, arXiv preprint (2026).
\newblock \href {https://doi.org/10.48550/arxiv.2601.19278}
  {\path{doi:10.48550/arxiv.2601.19278}}.

\bibitem{lin2025bita}
F.~Lin, H.~Yi, Y.~Yang, H.~Li, X.~Yu, G.~Lu, R.~Xiao, {BiTA}: Bi-directional
  tuning for lossless acceleration in large language models, Expert Systems
  with Applications 279 (2025).
\newblock \href {https://doi.org/10.1016/j.eswa.2025.127305}
  {\path{doi:10.1016/j.eswa.2025.127305}}.

\bibitem{wang2024opttree}
J.~Wang, Y.~Su, J.~Li, Q.~Xia, Z.~Ye, X.~Duan, Z.~Wang, M.~Zhang, {OPT-Tree}:
  Speculative decoding with adaptive draft tree structure, Transactions of the
  Association for Computational Linguistics 13 (2025) 188--199.

\bibitem{weng2025traversal}
Y.~Weng, Q.~Hu, X.~Chen, L.~Liu, D.~Mei, H.~Qiu, J.~Tian, Z.~Shi, Traversal
  verification for speculative tree decoding, arXiv preprint (2025).
\newblock \href {https://doi.org/10.48550/arxiv.2505.12398}
  {\path{doi:10.48550/arxiv.2505.12398}}.

\bibitem{zhang2026caddtree}
S.~Zhang, H.~Qiu, H.~He, Y.~Dai, Cost-aware diffusion draft trees for
  speculative decoding, arXiv preprint (2026).
\newblock \href {https://doi.org/10.48550/arxiv.2606.01813}
  {\path{doi:10.48550/arxiv.2606.01813}}.

\bibitem{shi2026specblock}
W.~Shi, Q.~Xu, F.~Deng, Y.~Wu, J.~Liu, Y.~Xu, H.~Chen, J.~Zhu, J.~Xu, X.~Huang,
  J.~Yang, X.~Zhou, {SpecBlock}: Block-iterative speculative decoding with
  dynamic tree drafting, arXiv preprint (2026).
\newblock \href {https://doi.org/10.48550/arxiv.2605.07243}
  {\path{doi:10.48550/arxiv.2605.07243}}.

\bibitem{luo2025recycling}
X.~Luo, Y.~Wang, Q.~Zhu, Z.~Zhang, X.~Zhang, Q.~Yang, D.~Xu,
  \href{https://aclanthology.org/2025.acl-long.338/}{Turning trash into
  treasure: Accelerating inference of large language models with token
  recycling}, in: Proceedings of the 63rd Annual Meeting of the Association for
  Computational Linguistics (Volume 1: Long Papers), 2025.
\newline\urlprefix\url{https://aclanthology.org/2025.acl-long.338/}

\bibitem{jin2026goose}
T.~Jin, P.~M. Nguyen, N.~Inoue, Goose: Anisotropic speculation trees for
  training-free speculative decoding, arXiv preprint (2026).
\newblock \href {https://doi.org/10.48550/arxiv.2604.02047}
  {\path{doi:10.48550/arxiv.2604.02047}}.

\bibitem{shen2026graft}
Y.~Shen, T.~Liu, X.~Hu, Q.~Kong, B.~Zhang, J.~Dai, J.~Zhang, S.~Ge, L.~Chen,
  Y.~Li, M.~Wan, C.~Wang, Draft less, retrieve more: Hybrid tree construction
  for speculative decoding, arXiv preprint (2026).
\newblock \href {https://doi.org/10.48550/arxiv.2605.20104}
  {\path{doi:10.48550/arxiv.2605.20104}}.

\bibitem{zhou2026csd}
X.~Zhou, F.~Liu, C.~Wang, X.~Zheng, H.~Zheng, M.~He, L.~Jiang, H.~Guan,
  \href{https://aclanthology.org/2026.acl-long.1369/}{Calibrated speculative
  decoding: Frequency-guided candidate selection for efficient inference}, in:
  Proceedings of the 64th Annual Meeting of the Association for Computational
  Linguistics (Volume 1: Long Papers), Association for Computational
  Linguistics, 2026, pp. 29677--29688.
\newblock \href {https://doi.org/10.18653/v1/2026.acl-long.1369}
  {\path{doi:10.18653/v1/2026.acl-long.1369}}.
\newline\urlprefix\url{https://aclanthology.org/2026.acl-long.1369/}

\bibitem{song2026mars}
J.~Song, X.~Wang, H.~Wang, X.~Lei, B.~Shi, S.~Han, E.~Yang, X.-W. Chang, L.~Ai,
  {MARS}: Unleashing the power of speculative decoding via margin-aware
  verification, arXiv preprint (2026).
\newblock \href {https://doi.org/10.48550/arxiv.2601.15498}
  {\path{doi:10.48550/arxiv.2601.15498}}.

\bibitem{chen2026edgeinference}
Z.~Chen, B.~Zhu, J.~Wang, H.~Shin, A.~Nallanathan, D.~T. Niyato, Network edge
  inference for large language models: Principles, techniques, and
  opportunities, ACM Computing Surveys 58~(12) (2026) 317:1--317:35.
\newblock \href {https://doi.org/10.1145/3809166} {\path{doi:10.1145/3809166}}.

\bibitem{zhu2026wirelesscaching}
B.~Zhu, Z.~Chen, L.~Zhao, H.~Shin, A.~Nallanathan, Enabling efficient large
  language model inference over wireless networks with caching, IEEE
  Transactions on Wireless Communications 25 (2026) 18326--18343.
\newblock \href {https://doi.org/10.1109/TWC.2026.3700460}
  {\path{doi:10.1109/TWC.2026.3700460}}.

\bibitem{qwen2025qwen3}
A.~Yang, A.~Li, B.~Yang, B.~Zhang, B.~Hui, B.~Zheng, B.~Yu, C.~Gao, C.~Huang,
  C.~Lv, C.~Zheng, D.~Liu, F.~Zhou, F.~Huang, F.~Hu, H.~Ge, H.~Wei, H.~Lin,
  J.~Tang, J.~Yang, J.~Tu, J.~Zhang, J.~Yang, J.~Yang, J.~Zhou, J.~Zhou,
  J.~Lin, K.~Dang, K.~Bao, K.~Yang, L.~Yu, L.~Deng, M.~Li, M.~Xue, M.~Li,
  P.~Zhang, P.~Wang, Q.~Zhu, R.~Men, R.~Gao, S.~Liu, S.~Luo, T.~Li, T.~Tang,
  W.~Yin, X.~Ren, X.~Wang, X.~Zhang, X.~Ren, Y.~Fan, Y.~Su, Y.~Zhang, Y.~Zhang,
  Y.~Wan, Y.~Liu, Z.~Wang, Z.~Cui, Z.~Zhang, Z.~Zhou, Z.~Qiu, {Qwen3} technical
  report, arXiv preprint (2025).
\newblock \href {https://doi.org/10.48550/arxiv.2505.09388}
  {\path{doi:10.48550/arxiv.2505.09388}}.

\bibitem{cobbe2021gsm8k}
K.~Cobbe, V.~Kosaraju, M.~Bavarian, M.~Chen, H.~Jun, L.~Kaiser, M.~Plappert,
  J.~Tworek, J.~Hilton, R.~Nakano, C.~Hesse, J.~Schulman, Training verifiers to
  solve math word problems, arXiv preprint (2021).
\newblock \href {https://doi.org/10.48550/arxiv.2110.14168}
  {\path{doi:10.48550/arxiv.2110.14168}}.

\bibitem{hendrycks2021math}
D.~Hendrycks, C.~Burns, S.~Kadavath, A.~Arora, S.~Basart, E.~Tang, D.~Song,
  J.~Steinhardt, Measuring mathematical problem solving with the {MATH}
  dataset, in: Proceedings of the Neural Information Processing Systems Track
  on Datasets and Benchmarks, Vol.~1, 2021.

\bibitem{lightman2023verify}
H.~Lightman, V.~Kosaraju, Y.~Burda, H.~Edwards, B.~Baker, T.~Lee, J.~Leike,
  J.~Schulman, I.~Sutskever, K.~Cobbe, Let's verify step by step, arXiv
  preprint (2023).
\newblock \href {https://doi.org/10.48550/arxiv.2305.20050}
  {\path{doi:10.48550/arxiv.2305.20050}}.

\bibitem{maa2025aime}
{Mathematical Association of America},
  \href{https://huggingface.co/datasets/MathArena/aime_2025}{American
  invitational mathematics examination ({AIME}), 2025}, benchmark copy hosted
  by MathArena (2025).
\newline\urlprefix\url{https://huggingface.co/datasets/MathArena/aime_2025}

\bibitem{chen2021humaneval}
M.~Chen, J.~Tworek, H.~Jun, Q.~Yuan, H.~P. d.~O. Pinto, J.~Kaplan, H.~Edwards,
  Y.~Burda, N.~Joseph, G.~Brockman, A.~Ray, R.~Puri, G.~Krueger, M.~Petrov,
  H.~Khlaaf, G.~Sastry, P.~Mishkin, B.~Chan, S.~Gray, N.~Ryder, M.~Pavlov,
  A.~Power, L.~Kaiser, M.~Bavarian, C.~Winter, P.~Tillet, F.~P. Such,
  D.~Cummings, M.~Plappert, F.~Chantzis, E.~Barnes, A.~Herbert-Voss, W.~H.
  Guss, A.~Nichol, A.~Paino, N.~Tezak, J.~Tang, I.~Babuschkin, S.~Balaji,
  S.~Jain, W.~Saunders, C.~Hesse, A.~N. Carr, J.~Leike, J.~Achiam, V.~Misra,
  E.~Morikawa, A.~Radford, M.~Knight, M.~Brundage, M.~Murati, K.~Mayer,
  P.~Welinder, B.~McGrew, D.~Amodei, S.~McCandlish, I.~Sutskever, W.~Zaremba,
  Evaluating large language models trained on code, arXiv preprint (2021).
\newblock \href {https://doi.org/10.48550/arxiv.2107.03374}
  {\path{doi:10.48550/arxiv.2107.03374}}.

\bibitem{austin2021mbpp}
J.~Austin, A.~Odena, M.~Nye, M.~Bosma, H.~Michalewski, D.~Dohan, E.~Jiang,
  C.~Cai, M.~Terry, Q.~Le, C.~Sutton, Program synthesis with large language
  models, arXiv preprint (2021).
\newblock \href {https://doi.org/10.48550/arxiv.2108.07732}
  {\path{doi:10.48550/arxiv.2108.07732}}.

\bibitem{jain2024livecodebench}
N.~Jain, K.~Han, A.~Gu, W.-D. Li, F.~Yan, T.~Zhang, S.~I. Wang,
  A.~Solar-Lezama, K.~Sen, I.~Stoica, {LiveCodeBench}: Holistic and
  contamination free evaluation of large language models for code, in:
  International Conference on Learning Representations, 2025.

\bibitem{zheng2023mtbench}
L.~Zheng, W.-L. Chiang, Y.~Sheng, S.~Zhuang, Z.~Wu, Y.~Zhuang, Z.~Lin, Z.~Li,
  D.~Li, E.~P. Xing, H.~Zhang, J.~E. Gonzalez, I.~Stoica, Judging
  {LLM}-as-a-judge with {MT-Bench} and chatbot arena, in: Advances in Neural
  Information Processing Systems, 2023.

\bibitem{hermann2015cnn}
K.~M. Hermann, T.~Ko\v{c}isk\'{y}, E.~Grefenstette, L.~Espeholt, W.~Kay,
  M.~Suleyman, P.~Blunsom, Teaching machines to read and comprehend, in:
  Advances in Neural Information Processing Systems, 2015.

\bibitem{zhou2023ifeval}
J.~Zhou, T.~Lu, S.~Mishra, S.~Brahma, S.~Basu, Y.~Luan, D.~Zhou, L.~Hou,
  Instruction-following evaluation for large language models, arXiv preprint
  arXiv:2311.07911 (2023).
\newblock \href {https://doi.org/10.48550/arXiv.2311.07911}
  {\path{doi:10.48550/arXiv.2311.07911}}.

\bibitem{chen2022softwareoffloading}
Z.~Chen, W.~Yi, A.~S. Alam, A.~Nallanathan, Dynamic task software
  caching-assisted computation offloading for multi-access edge computing, IEEE
  Transactions on Communications 70~(10) (2022) 6950--6965.
\newblock \href {https://doi.org/10.1109/TCOMM.2022.3200109}
  {\path{doi:10.1109/TCOMM.2022.3200109}}.

\end{thebibliography}

\clearpage
\appendix
\counterwithin{table}{section}
\counterwithin{figure}{section}
\numberwithin{equation}{section}
\renewcommand{\theHtable}{appendix.\Alph{section}.\arabic{table}}
\renewcommand{\theHfigure}{appendix.\Alph{section}.\arabic{figure}}
\renewcommand{\theHequation}{appendix.\Alph{section}.\arabic{equation}}

\titleformat{\section}{\large\bfseries\color{ink}}{Appendix~\thesection}{.65em}{}
\section{Algorithmic Details}\label{app:algorithms}

\subsection{Decoding-Round Pseudocode}

\begin{algorithm}[H]
\caption{\method{} Decoding Round}
\label{alg:retree-recovery}
\raggedright
\textbf{Input}: committed prefix $x$, selected root $b$, target $M$, drafter $D$,
budget $N$, memory $\mathcal{M}$\\
\textbf{Output}: newly committed segment and next root, or termination
\begin{algorithmic}[1]
\STATE Compute block-draft distributions and request-local path counts.
\STATE Build $\mathcal{T}$ by draft-rank expansion and scored heap selection (Appendix~\ref{app:path-allocation}).
\STATE Run one ancestor-masked target pass over $b$ and the selected nodes.
\STATE Set current node $i$ to the root and committed segment $P\gets[b]$.
\LOOP
    \STATE Select $v$ from $\ell_i$: argmax at $T=0$, target sampling at $T=1$.
    \IF{$v\in\mathcal{S}_{\mathrm{stop}}$}
        \STATE \textbf{return} $\operatorname{emit}(P)\mathbin{\|}[v]$ and terminate generation.
    \ENDIF
    \IF{a child of $i$ has token $v$}
        \STATE Let $u$ be this exact child.
    \ELSE
        \STATE Set $u$ to the result of Algorithm~\ref{alg:appendix-recovery} at $i$
        if it has children; otherwise set $u$ to failure.
        \IF{recovery fails}
            \STATE Retain the KV cache of $P$; \textbf{return} $\operatorname{emit}(P)\mathbin{\|}[v]$
            with $v$ as the next root.
        \ENDIF
    \ENDIF
    \STATE Append token $u$ to $P$ and set $i\gets u$; the next step uses $\ell_u$.
\ENDLOOP
\end{algorithmic}
\end{algorithm}

The function $\operatorname{emit}(P)$ omits the root if the preceding
round already output it; that root is not counted twice. Only the first round
newly outputs its input root. A leaf has
no children, so its target-selected token terminates the round through the
failure branch. Multiple successful recoveries can precede that termination.
The application also truncates at its configured generation-length limit.

Let $K_r$ and $K_u$ be the recovery and update limits, and $d_i$ the number
of children at a mismatch. After child ranking, one attempt needs
$O(K_r+K_u)$ lookups and logit comparisons. A full comparison sort additionally
costs $O(d_i\log d_i)$; per-round recovery work sums over all visited mismatch
nodes. The target scores the same preselected nodes throughout this traversal.

\subsection{Path-Guided Tree Allocation}\label{app:path-allocation}

Path guidance changes how draft candidates consume the fixed tree budget
without altering target verification or introducing a learned head. Its
request-local, rank-gated bonus uses counts from the visible prompt and
committed prefix. The heap priority is
\begin{equation}
    S_{\mathrm{tree}}(u_{1:d}) =
    \sum_{i=1}^{d}\log q_i(u_i)
    + \beta \sum_{i=1}^{d} B_i(u_i),
    \label{eq:appendix-path-score}
\end{equation}
where the cap on $B_i$ bounds this allocation bonus; it is not an acceptance
criterion.

To make the parent dependence explicit, let $p=u_{1:i-1}$ be a candidate
parent prefix after the root. The incremental score of child token $a$ is
\begin{equation}
    g_i(a\mid p)=\log q_i(a)+\beta B_i(a;p),\qquad
    S_{\mathrm{tree}}(pa)=S_{\mathrm{tree}}(p)+g_i(a\mid p).
    \label{eq:parent-local-priority}
\end{equation}
Here $B_i(a;p)$ is Eq.~(\ref{eq:path-bonus}) evaluated using the suffix before
$a$ in $(x_{1:t},b,p)$. The count table $C$ is still formed only from the
visible prompt and committed prefix; speculative prefixes query it without
being counted as observations. Exposed siblings share the same parent score,
so their relative priorities depend on $g_i$. Across parents the heap compares
full prefix scores. The block distribution $q_i$ is shared at depth $i$,
whereas the path bonus depends on $p$.

\paragraph{Candidate order and expansion}
At each depth $i$, retain $K=\min(N,|\mathcal{V}|)$ tokens
$a_{i,1},\ldots,a_{i,K}$ in descending draft probability $q_i$, where
$\mathcal{V}$ is the vocabulary. This ordering is shared across parents and
is not recomputed after adding the path bonus. Initialize the heap with the
one-token prefix $a_{1,1}$ after root $b$. When prefix $p a_{i,r}$ is popped,
add its final token as a node under the already selected parent $p$. If
$r<K$, expose sibling prefix $p a_{i,r+1}$; if $i<L$, expose child prefix
$p a_{i,r}a_{i+1,1}$. Each new entry receives its own full prefix score from
Eq.~(\ref{eq:parent-local-priority}), with the bonus evaluated on that branch.
Repeat until $N$ non-root nodes are selected or the heap is empty. Equal heap
priorities are resolved by parent insertion index, then depth and draft rank;
equal draft probabilities follow the backend top-$K$ ordering.

Best-first selection refers only to the exposed heap frontier. A later
draft-ranked sibling may have a larger augmented score but remain unexposed,
and a positive bonus may make a child's score exceed its parent's. The
procedure is therefore a prefix-closed allocation heuristic, without a global
top-$N$ or optimality guarantee. Verification remains conditioned on the
selected tree path.

\subsection{Recovery Rule and Online Memory}

This appendix expands the recovery rule defined in the main text. Recovery is invoked only after exact tree following fails at a
tree node. Let $v$ be the target posterior token at that node, and let $C(i)$
be the children already present under node $i$. Prior initialization and online
updates build a table
$\mathcal{M}$ over tree-local sibling divergences:
\begin{equation}
    \mathcal{M}(u,v)=\sum_{r\in\mathcal{E}_{<\mathrm{now}}}\mathbf{1}\!\left[
    \begin{array}{c}
    v_r=v,\quad u\in\mathrm{TopK}_{K_u}(C_r^{\mathrm{eligible}}),\\[0.35em]
    u\neq v_r,\quad u,v_r\notin\mathcal{S}_{\mathrm{stop}}
    \end{array}
    \right],
    \label{eq:appendix-memory}
\end{equation}
where $\mathcal{E}_{<\mathrm{now}}$ contains recorded mismatch events from prior
initialization and completed online updates, excluding the current event.
At event $r$, $v_r$ is the target posterior token and
$C_r^{\mathrm{eligible}}$ contains the exposed children after removing exact
matches and stop tokens; it is empty if $v_r$ is a stop token.
The top-$K_u$ children are selected by the target logits at that event's node,
after this filtering. Thus each recorded child increments only its observed
pair $(u,v_r)$, rather than counts for other target tokens.

At inference, a child $u\in C(i)$ is recoverable only if
\begin{equation}
    \mathcal{M}(u,v)\geq \lambda,\qquad
    \ell_i(u)-\ell_i(v)\geq \log \rho,\qquad
    u,v\notin\mathcal{S}_{\mathrm{stop}},
    \label{eq:appendix-gate}
\end{equation}
where $\ell_i(\cdot)$ is the target logit at node $i$, $\lambda$ is the
frequency threshold, and $\rho$ is the target-support ratio. The
frequency gate is evaluated before the online update. Thus, the current
mismatch cannot make itself immediately recoverable. This order applies
whenever online updates are enabled.
For a fixed tree, logit vector, and memory state, increasing either $\rho$ or
$\lambda$ can only remove eligible siblings. These thresholds therefore define
a conservative-to-aggressive recovery frontier. The throughput runs
use $(\rho,\lambda)=(0.01,6)$. The additional CSD-style and MARS-style
measurements in Table~\ref{tab:relaxed-controls} are indexed by observed
committed-length increases; these labels are not gate values. Neither the
default thresholds nor a throughput comparison alone establishes a
quality-optimal operating point.

\begin{algorithm}[ht]
\caption{Target-Gated Sibling Recovery}
\label{alg:appendix-recovery}
\raggedright
\textbf{Input}: node $i$, children $C(i)$, target token $v$, logits $\ell_i$,
memory $\mathcal{M}$\\
\textbf{Output}: recovered child index or failure
\begin{algorithmic}[1]
\STATE Rank children $u\in C(i)$ by $\ell_i(u)$.
\STATE For the first $K_r$ ranked children, store
$f(u)=\mathbf{1}[\mathcal{M}(u,v)\geq\lambda]$ before updates.
\IF{online update is enabled}
    \STATE Record up to $K_u$ eligible pairs using Eq.~(\ref{eq:appendix-memory}).
\ENDIF
\FOR{each child $u$ among the first $K_r$ ranked children}
    \IF{$u$ or $v$ is a stop token}
        \STATE continue
    \ENDIF
    \IF{$f(u)$ and $\ell_i(u)-\ell_i(v)\geq\log\rho$}
        \STATE \textbf{return} the index of child $u$
    \ENDIF
\ENDFOR
\STATE return failure
\end{algorithmic}
\end{algorithm}

\subsection{Budget-Sweep Metrics}

The main experiments report speedup, accepted length, and pre-verification
overhead. For the budget sweep we additionally use the amortized construction
cost
\begin{equation}
    \mathrm{Cost}(N)=
    \frac{\mathrm{pre\mbox{-}verification\ latency}(N)}
    {\tau(N)} ,
    \label{eq:appendix-cost}
\end{equation}
where $N$ is the tree budget and $\tau(N)$ is the mean accepted length. This
metric separates two effects that are often conflated: a method may accept a
longer path, but still lose throughput if each accepted token requires much
more branch-construction work. This diagnostic excludes the target verification
pass. Decoding speedup summarizes timed latency across all decoding stages
under the benchmark protocol. Lower cost is
better. Figure~\ref{fig:domino-budget}
plots this trade-off, and Table~\ref{tab:domino-budget-full} gives the complete
numeric values.

\section{Experimental Settings and Accuracy}\label{app:settings}

\subsection{Implementation Notes}

All reported \method{} runs use the same DFlash drafter as the corresponding
DFlash baseline; \method{} changes only the inference-time tree allocation and
verification policy. The block size is 16, and the budget sweep uses tree
budgets $N\in\{16,32,64,128,256\}$ at temperatures 0.0 and 1.0. Benchmark
decoding uses a maximum of 2048 generated tokens, while prior initialization uses a
shorter maximum generation length to collect divergence statistics efficiently.
The released scripts fix the dataset order and random seeds used for shuffling.
Before initialization, normalized-prompt hashes are compared with all evaluation
prompts and any collision is removed. Each reported configuration is then
evaluated over the specified split.

For the path-guided heap, we use the rank-gated n-gram variant. The default
settings are maximum n-gram order 4, context window 2048, rank cap 8, bonus
weight 0.15, logarithmic count scaling, longer-match weight 1.5, and maximum
per-token bonus 6.0. For sibling recovery, the memory uses frequency threshold
$\lambda=6$, target-support ratio $\rho=0.01$, update record top-k 8, and rescue
top-k 8. The main experiments initialize the memory from a prior table and then
update it online. Each update follows the pre-update frequency check in
Algorithm~\ref{alg:appendix-recovery}.
These settings keep the method gradient-free and avoid additional target-model
passes during decoding.

We initialize the history table with a one-time forward-only collection pass at
temperature 0.6, with 2,000 samples for most
domains and all 7,500 examples from the seven original-MATH training
configurations for competition mathematics; no repeated sampling is used. The GSM8K
training split supplies the math-word-problem source, the original MATH training
set supplies the competition-math source, the MBPP training split supplies a
code-domain proxy, and the CNN/DailyMail training split
\citep{hermann2015cnn} supplies a chat-domain proxy. The
HumanEval, MATH-500, AIME25, LiveCodeBench, and MT-Bench evaluation prompts are
never used to build the prior. Exact normalized-prompt deduplication provides a
final overlap check before collection. The resulting task-domain priors are
merged before evaluation, after which the same counts evolve online. Only
integer counts for token pairs $(u,v)$ exposed as non-stop siblings are retained.
Lookup cost is
constant in the vocabulary size and linear only in the small ranked sibling set
scanned at a mismatch. During online evolution, completed earlier verification
events may affect later decisions, but the pre-update snapshot in
Algorithm~\ref{alg:appendix-recovery} prevents an event from rescuing itself.
Neither initialization nor online evolution uses benchmark labels.

\subsection{Additional Relaxed-Verification Controls}
\label{app:relaxed-control-protocol}

Table~\ref{tab:relaxed-controls} contains Qwen3-4B measurements at temperature
0. The DFlash control uses a block of size 16 and CSD-style recovery; the
DDTree control uses 16 non-root nodes and MARS-style verification. Each is
compared with its own exact base decoder. Writing $\tau_m$ and
$\tau_{\mathrm{base}(m)}$ for their mean committed lengths, the row label is
\begin{equation}
    \Delta\tau_m=100\left(
        \frac{\tau_m}{\tau_{\mathrm{base}(m)}}-1\right)\%.
    \label{eq:control-length-gain}
\end{equation}
The 5\%, 10\%, and 15\% rows therefore index observed length gains, not
identical thresholds, absolute lengths, or quality levels across the two
methods. The ReTree setting $(\rho,\lambda)=(0.01,6)$ does not specify either
control's gate settings. Per-point gate settings and paired quality scores
are unavailable for these operating points. Table~\ref{tab:heldout-controls}
reports paired quality for the fixed Qwen3-8B comparison.

\subsection{Task Accuracy and Extraction Coverage}
\label{app:quality-accounting}

Section~\ref{sec:task-quality} uses the main decoder settings with 16
non-root tree nodes, a DFlash block size of 16, and a 2,048-token generation
limit. For Table~\ref{tab:accuracy}, \method{} loads its calibrated
history table at the start of each run and updates counts after the
current mismatch's frequency check. The $T=0$ MATH-500 comparison uses
400 fixed holdout problems, with 100 problems reserved for operating-point
selection. Final answers are extracted and normalized for common numeric
and \LaTeX{} forms. Accuracy divides correct answers by the total number of
problems. Unparseable predictions count as incorrect.

HumanEval reports base-suite pass@1 on all 164 problems. For MT-Bench,
each method generates both turns of all 80 conversations. A local
Llama-3.1-8B-Instruct judge scores the generations with FastChat-style
prompts. The average of the two turn scores is the conversation score.
The paired bootstrap intervals resample problems for code and conversations
for chat.

For Table~\ref{tab:heldout-controls}, \method{} holds its path-guided
tree's calibrated history fixed, and the CSD-style control holds its
linear-draft history fixed. Both use the same frequency and target-support
thresholds. The MARS-style control uses a raw-logit ratio threshold of 0.97.
The intervals resample paired problems. The primary $T=1$ Qwen3-8B math comparison uses the fixed holdout with
sampling seeds 0, 1, and 2 (Appendix~\ref{app:stochastic-revision}).
The HumanEval base-suite comparison and the earlier full-benchmark math
comparison use the same three seeds. On the full MATH-500 benchmark,
\method{} answers 3, 2, and 3 fewer
problems correctly than DDTree at seeds 0, 1, and 2, respectively. Each
seed in the earlier comparison covers 500 problems, including the 100
operating-point selection problems. This gives a net difference of eight
correct answers across 1,500 problem--seed evaluations.

Table~\ref{tab:legacy-accuracy} retains the earlier conditional results for
Qwen3-4B. In that evaluation, MATH-500 is capped at 128 examples after
shuffling with seed 0. Its evaluator excludes records without extracted
predictions or references.

For a common evaluation set $E$ with valid reference answers, let $R_m$
contain the examples for which method $m$ yields a valid extracted answer,
and let $C_m\subseteq R_m$ contain its correct answers. Then
\begin{equation}
    A_m^{\mathrm{ext}}=100\frac{|C_m|}{|R_m|},\qquad
    c_m=\frac{|R_m|}{|E|},\qquad
    A_m^{\mathrm{all}}=100\frac{|C_m|}{|E|}=c_m A_m^{\mathrm{ext}},
    \label{eq:extraction-coverage}
\end{equation}
where $A_m^{\mathrm{ext}}$ and $A_m^{\mathrm{all}}$ are percentages and $c_m$
is extraction coverage. The conditional score requires $|R_m|>0$; if
$R_m$ is empty it is undefined, while full-set accuracy is zero. Full-set
accuracy treats an unparseable prediction as incorrect. Reference-invalid
examples must be excluded identically for every method before defining $E$.
The earlier evaluation does not provide the coverage needed to convert its
conditional scores to accuracy on a common set.

The earlier conditional evaluation showed differences between exact greedy
baselines. Appendix~\ref{app:fp32-audit} reports an additional same-input
audit of DFlash and DDTree against target autoregressive decoding on MATH-500.

\section{Additional Budget and Recovery Results}\label{app:results}

This appendix gives the numeric budget sweep and recovered-token counts used in
the main-paper analysis. Table~\ref{tab:domino-budget-full} makes the curves in
Figure~\ref{fig:domino-budget} reproducible, and
Table~\ref{tab:round-latency-full} reports the complete per-round latency
breakdown. In addition,
Figure~\ref{fig:appendix-recovery} reports where sibling recovery contributes
additional accepted tokens.

\subsection{Reading the Budget Sweep}

Table~\ref{tab:domino-budget-full} gives the values plotted in
Figure~\ref{fig:domino-budget}: speedup, accepted length, pre-verification
latency, and latency per accepted token. These columns separate path quality
from construction cost. A method can accept more tokens per verification round
but still decode more slowly if the extra branch construction is too
expensive.

\begin{table}[!htp]
\centering

\caption{Full Qwen3-4B budget sweep. Cost is pre-verification latency divided
by mean accepted length. The task set comprises
GSM8K, MATH-500, AIME25, HumanEval, MBPP, LCB, and
MT-Bench. Higher speedup/$\tau$ is better; lower Lat./Cost is better.}
\label{tab:domino-budget-full}

\small
\begin{tabular*}{\linewidth}{@{\extracolsep{\fill}}r l r r r r@{}}
\toprule
Budget & Method & Speedup $\uparrow$ & $\tau\uparrow$ & Lat. (ms) $\downarrow$ & Cost (ms/token) $\downarrow$ \\
\midrule
\multicolumn{6}{c}{Temperature $=0.0$} \\
\midrule
16 & DDTree & 4.81$\times$ & 7.31 & \textbf{5.03} & 0.69 \\
 & DominoTree & 5.02$\times$ & \textbf{8.34} & 6.36 & 0.76 \\
 & \method{} & \textbf{5.31$\times$} & 8.25 & 5.62 & \textbf{0.68} \\
\addlinespace[2pt]
32 & DDTree & 5.25$\times$ & 7.99 & \textbf{5.04} & \textbf{0.63} \\
 & DominoTree & 5.28$\times$ & \textbf{9.39} & 8.12 & 0.86 \\
 & \method{} & \textbf{5.69$\times$} & 8.90 & 5.81 & 0.65 \\
\addlinespace[2pt]
64 & DDTree & 5.52$\times$ & 8.41 & \textbf{5.07} & \textbf{0.60} \\
 & DominoTree & 5.11$\times$ & \textbf{10.24} & 11.73 & 1.15 \\
 & \method{} & \textbf{5.92$\times$} & 9.30 & 5.90 & 0.63 \\
\addlinespace[2pt]
128 & DDTree & 5.57$\times$ & 8.79 & \textbf{5.27} & \textbf{0.60} \\
 & DominoTree & 4.33$\times$ & \textbf{10.81} & 18.81 & 1.74 \\
 & \method{} & \textbf{5.90$\times$} & 9.62 & 6.18 & 0.64 \\
\addlinespace[2pt]
256 & DDTree & 4.73$\times$ & 9.06 & \textbf{5.57} & \textbf{0.61} \\
 & DominoTree & 2.99$\times$ & \textbf{11.34} & 32.47 & 2.86 \\
 & \method{} & \textbf{5.04$\times$} & 9.90 & 6.73 & 0.68 \\
\midrule
\multicolumn{6}{c}{Temperature $=1.0$} \\
\midrule
16 & DDTree & 4.33$\times$ & 6.60 & \textbf{5.26} & 0.80 \\
 & DominoTree & 4.29$\times$ & 7.14 & 6.40 & 0.90 \\
 & \method{} & \textbf{4.96$\times$} & \textbf{7.75} & 5.89 & \textbf{0.76} \\
\addlinespace[2pt]
32 & DDTree & 4.71$\times$ & 7.22 & \textbf{5.19} & 0.72 \\
 & DominoTree & 4.54$\times$ & 8.08 & 8.20 & 1.01 \\
 & \method{} & \textbf{5.28$\times$} & \textbf{8.26} & 5.88 & \textbf{0.71} \\
\addlinespace[2pt]
64 & DDTree & 4.91$\times$ & 7.55 & \textbf{5.27} & \textbf{0.70} \\
 & DominoTree & 4.38$\times$ & \textbf{8.82} & 11.72 & 1.33 \\
 & \method{} & \textbf{5.40$\times$} & 8.51 & 6.01 & 0.71 \\
\addlinespace[2pt]
128 & DDTree & 5.00$\times$ & 7.91 & \textbf{5.37} & \textbf{0.68} \\
 & DominoTree & 3.73$\times$ & \textbf{9.41} & 18.83 & 2.00 \\
 & \method{} & \textbf{5.39$\times$} & 8.84 & 6.38 & 0.72 \\
\addlinespace[2pt]
256 & DDTree & 4.31$\times$ & 8.24 & \textbf{5.83} & \textbf{0.71} \\
 & DominoTree & 2.58$\times$ & \textbf{9.92} & 32.79 & 3.31 \\
 & \method{} & \textbf{4.59$\times$} & 9.09 & 7.19 & 0.79 \\
\bottomrule
\end{tabular*}
\end{table}

\subsection{Compatibility with Learned Tree Proposals}

Target-Gated Sibling Recovery is a verifier-side decision rule, so it can also
be attached to a learned tree proposal. Table~\ref{tab:domino-recovery-compat}
applies the same recovery logic to DominoTree.

\begin{table}[!htp]
\centering
\caption{Compatibility study on Qwen3-4B. Each cell reports
speedup/$\tau$ for DominoTree and DominoTree with Target-Gated Sibling Recovery;
higher is better.}
\label{tab:domino-recovery-compat}
\small
\renewcommand{\arraystretch}{1.12}
\begin{tabular*}{\linewidth}{@{\extracolsep{\fill}}llccccc@{}}
\toprule
Temp. & Method & 16 & 32 & 64 & 128 & 256 \\
\midrule
0.0 & DominoTree
& 5.02/8.34 & 5.28/9.39 & 5.11/10.24 & 4.33/10.81 & 2.99/11.34 \\
& DT + Rec.
& \textbf{5.60/9.23} & \textbf{5.74/10.17} & \textbf{5.51/10.98}
& \textbf{4.61/11.47} & \textbf{3.19/11.92} \\
\midrule
1.0 & DominoTree
& 4.29/7.14 & 4.54/8.08 & 4.38/8.82 & 3.73/9.41 & 2.58/9.92 \\
& DT + Rec.
& \textbf{5.06/8.41} & \textbf{5.31/9.40} & \textbf{5.01/10.04}
& \textbf{4.15/10.58} & \textbf{2.90/11.00} \\
\bottomrule
\end{tabular*}
\end{table}

The result is not used as the main comparison because it combines \method{}'s
recovery with an additional learned branch scorer. It is instead a compatibility
study: recovery remains useful even when branch quality is improved by a
correction-head tree.

\subsection{Reading the Recovery Counts}

\begin{figure}[!htbp]
\centering
\includegraphics[width=\textwidth]{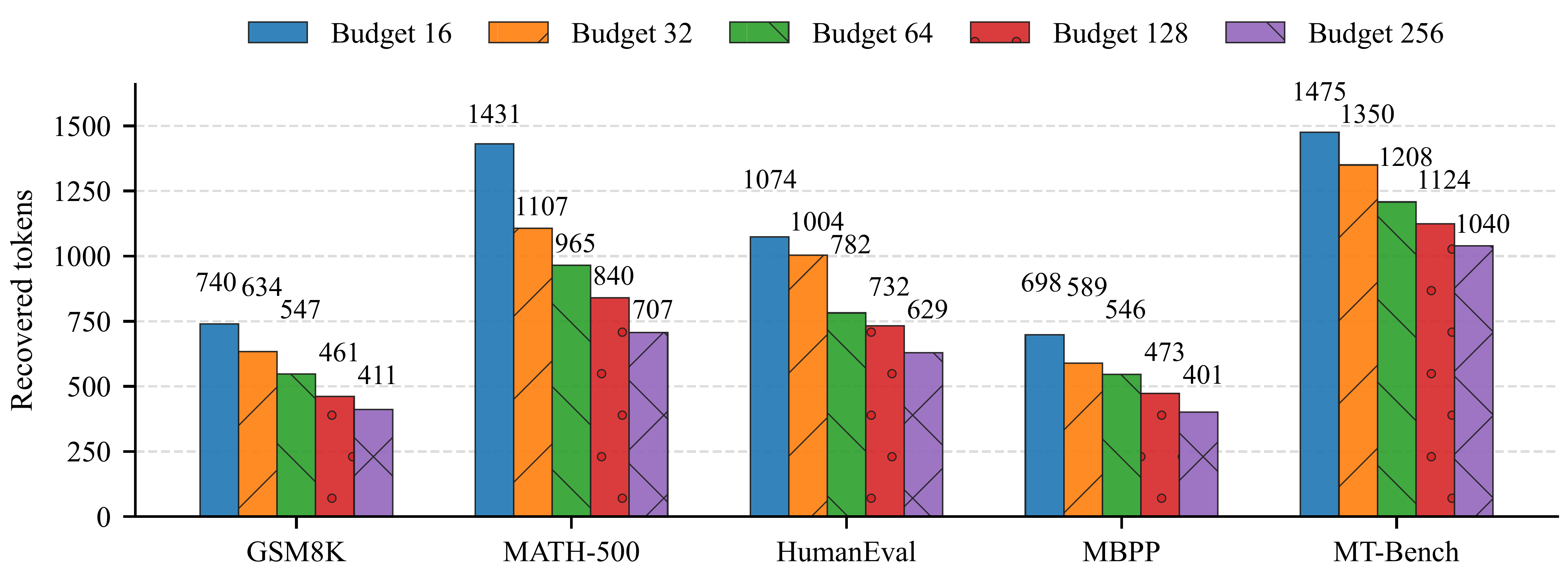}
\caption{Recovered tokens by tree budget on the logged Qwen3-4B temperature-0.0
five-task subset. Bars show additional tokens accepted by Target-Gated Sibling
Recovery. OpenAI Codex assisted with visual refinement.}
\label{fig:appendix-recovery}
\end{figure}

Figure~\ref{fig:appendix-recovery} reports recovered-token counts for
Qwen3-4B at temperature 0 on the five-task subset. Counts decline with budget
in these runs. This is consistent with increased coverage by exact tree
following, but counts also depend on the number of requests, output lengths,
and the generated trajectories. A recovery-rate claim requires normalization
by generated tokens or eligible mismatch events.

Tasks are plotted separately because their output structures and lengths differ.
These counts describe where recovery was used; they do not quantify semantic
equivalence, task accuracy, or the fraction of requests whose outputs changed.

\subsection{Complete Round Latency}

The pre-verification latency in Table~\ref{tab:domino-budget-full} isolates
proposal and construction work. Table~\ref{tab:round-latency-full} additionally
reports the target pass and post-verification processing, so that
\begin{equation}
L_{\mathrm{round}}=L_{\mathrm{pre}}+L_{\mathrm{target}}+L_{\mathrm{post}}.
\end{equation}

\begin{table}[!htbp]
\centering
\caption{Complete Qwen3-4B latency decomposition in milliseconds per decoding
round, averaged over the seven evaluation tasks. Recovery is a
subset of ReTree's Post stage and appears in brackets; it is not added again to
Total.}
\label{tab:round-latency-full}
\small
\setlength{\tabcolsep}{3pt}
\begin{tabular*}{\textwidth}{@{\extracolsep{\fill}}r*{8}{r}@{}}
\toprule
& \multicolumn{4}{c}{\method{}} & \multicolumn{4}{c}{DominoTree} \\
\cmidrule(lr){2-5}\cmidrule(lr){6-9}
TB & Pre & Target & Post [Rec.] & Total & Pre & Target & Post & Total \\
\midrule
\multicolumn{9}{c}{Temperature $=0.0$} \\
16  & 5.62 & 19.56 & 1.14 [0.12] & 26.32 & 6.36 & 18.84 & 0.82 & 26.02 \\
32  & 5.81 & 20.06 & 1.14 [0.12] & 27.00 & 8.12 & 18.77 & 0.83 & 27.72 \\
64  & 5.90 & 19.80 & 1.17 [0.13] & 26.88 & 11.73 & 19.16 & 0.85 & 31.75 \\
128 & 6.18 & 20.62 & 1.22 [0.15] & 28.01 & 18.81 & 20.55 & 0.87 & 40.24 \\
256 & 6.73 & 25.48 & 1.28 [0.16] & 33.49 & 32.47 & 25.28 & 0.92 & 58.67 \\
\midrule
\multicolumn{9}{c}{Temperature $=1.0$} \\
16  & 5.89 & 19.84 & 1.29 [0.13] & 27.02 & 6.40 & 19.00 & 0.94 & 26.34 \\
32  & 5.88 & 19.57 & 1.30 [0.13] & 26.75 & 8.20 & 19.03 & 0.96 & 28.19 \\
64  & 6.01 & 19.55 & 1.29 [0.14] & 26.85 & 11.72 & 18.92 & 0.97 & 31.61 \\
128 & 6.38 & 20.72 & 1.37 [0.16] & 28.47 & 18.83 & 20.30 & 1.00 & 40.13 \\
256 & 7.19 & 25.38 & 1.59 [0.17] & 34.16 & 32.79 & 25.20 & 1.25 & 59.24 \\
\bottomrule
\end{tabular*}
\end{table}

For \method{}, recovery is timed inside $L_{\mathrm{post}}$. It reuses logits
from $L_{\mathrm{target}}$ and therefore adds control-flow latency but no second
target-model forward. The 0.12--0.17 ms Recovery column is already included in
Post and Total.

\subsection{Reporting Scope}

The latency column in Table~\ref{tab:domino-budget-full} covers
draft proposal, tree construction, and pre-verification bookkeeping per
round. Cost divides this latency by committed length. Both metrics cover
work before target verification.

The reported aggregates weight the seven tasks equally. Mean speedup is not
reconstructed from mean committed length and mean round latency: an average
of task-level ratios generally differs from a ratio of averages.

All rows use the main experiments' task set, generation limit, online memory
updates, and stop-token exclusions. Together, Tables~\ref{tab:domino-budget-full}
and~\ref{tab:round-latency-full} show \method{}'s modest pre-verification
overhead over DDTree and lower construction cost per committed token than
DominoTree.

\FloatBarrier
\section{Earlier Conditional Math Scores}
\label{app:legacy-quality}

These results retain the original exact-match scores on records with extracted
answers and references. The common-set analysis in Table~\ref{tab:accuracy}
uses a separate math evaluation protocol.

\begin{table}[H]
\centering
\caption{Conditional exact-match accuracy on Qwen3-4B at the 16-node budget.
Percentages use each method's records with extracted predictions and references;
they are not full-set accuracy. MATH-500 uses up to 128 examples.}
\label{tab:legacy-accuracy}
\small
\setlength{\tabcolsep}{3pt}
\begin{tabular*}{\columnwidth}{@{\extracolsep{\fill}}llccc@{}}
\toprule
Temp. & Method & GSM8K & MATH-500 & AIME25 \\
\midrule
0.0 & DFlash & 91.4\% & 70.3\% & 13.3\% \\
& DDTree & 91.4\% & 68.0\% & 10.0\% \\
& \method{} & 91.4\% & 69.0\% & 13.3\% \\
\midrule
1.0 & DFlash & 92.2\% & 72.7\% & 16.7\% \\
& DDTree & 90.6\% & 74.2\% & 16.7\% \\
& \method{} & 91.4\% & 74.2\% & 16.7\% \\
\bottomrule
\end{tabular*}
\end{table}

\section{Additional Verification Results}
\label{app:additional-verification}

\subsection{Relaxed-Verification Speed Sweep}

Table~\ref{tab:relaxed-controls} reports the Qwen3-4B speed sweep.
Appendix~\ref{app:relaxed-control-protocol} defines its length-gain labels.

\begin{table}[H]
\centering
\caption{Measured relaxed-verification speedup over AR on Qwen3-4B, $T=0$.
$\Delta\tau$ is relative to the corresponding base decoder: DFlash
(4.68$\times$) or DDTree (4.81$\times$). \method{} reaches 5.31$\times$.
The operating points are not matched by task quality.}
\label{tab:relaxed-controls}
\small
\begin{tabular*}{\linewidth}{@{\extracolsep{\fill}}rcc@{}}
\toprule
$\Delta\tau$ & DFlash + CSD-style recovery & DDTree + MARS-style verification \\
\midrule
5\% & 4.86$\times$ & 5.01$\times$ \\
10\% & 5.11$\times$ & 5.23$\times$ \\
15\% & 5.32$\times$ & 5.47$\times$ \\
\bottomrule
\end{tabular*}
\end{table}

\subsection{History Gating and Branch Continuation}
\label{app:mechanism-controls}

This controlled comparison uses the 400-problem MATH-500 holdout, greedy
decoding, frozen histories, and a 16-node heap tree. Both targets use the
main recovery thresholds. The probability-only control disables the
frequency gate. The two frequency-gated variants
use the same history rule and differ in whether they continue along the
selected branch after a replacement. Table~\ref{tab:mechanism-controls}
reports task accuracy for the three variants and relative end-to-end
generation throughput for the stop-versus-continue comparison. The
end-to-end timing includes target prefill and the initial draft stage.

\begin{table}[H]
\centering
\caption{Recovery variants on the 400-problem MATH-500 holdout. End-to-end
throughput for the two frequency-gated variants is normalized to the stop
variant within each model.}
\label{tab:mechanism-controls}
\small
\begin{tabular*}{\linewidth}{@{\extracolsep{\fill}}llrr@{}}
\toprule
Target & Recovery variant & Correct & Relative E2E throughput \\
\midrule
Qwen3-4B & Probability only & 291/400 & --- \\
         & Probability + frequency, stop & 297/400 & $1.000\times$ \\
         & Probability + frequency, continue & 296/400 & $1.026\times$ \\
Qwen3-8B & Probability only & 296/400 & --- \\
         & Probability + frequency, stop & 301/400 & $1.000\times$ \\
         & Probability + frequency, continue & 299/400 & $1.033\times$ \\
\bottomrule
\end{tabular*}
\end{table}

With continuation enabled, adding the frequency gate raises the accuracy
point estimate by 1.25 and 0.75 percentage points on Qwen3-4B and Qwen3-8B,
respectively. The paired
95\% accuracy intervals are $[-2.00,+4.50]$ and $[-1.75,+3.25]$ percentage
points. This comparison uses the same probability threshold within each model.

With both gates enabled, continuation yields about one strictly matched
descendant per recovered token (1.18 and 0.98 for Qwen3-4B and Qwen3-8B).
The paired accuracy changes relative to stopping are
$-0.25$ and $-0.50$ percentage points, with 95\% intervals of
$[-2.50,+2.25]$ and $[-2.75,+1.50]$ percentage points.

A separate round-level check recorded approximate increases in committed
tokens per round of 8\% and 10\%, and in time per round of 2.5\% and 3.0\%, for
Qwen3-4B and Qwen3-8B. For a single target forward per round, the reciprocal
of committed length implies roughly 7.4\% and 9.1\% fewer target rounds per
1,000 committed tokens. Dividing the relative committed length by the
relative round time gives round-based throughput gains of about 5.4\%
and 6.8\%. These are derived from the round averages. The end-to-end
measurements in Table~\ref{tab:mechanism-controls} use request timing.

\subsection{Path Guidance and Repeated Timings}
\label{app:path-timing}

We compare all four component settings on the Qwen3-8B MATH-500 holdout
at $T=0$ with 16 nodes and frozen priors. Recovery uses the main thresholds.
Table~\ref{tab:path-holdout-quality} reports task accuracy and also counts
strictly matched descendants per recovered token. From Recovery-only to
full \method{}, this ratio rises from 0.98 to 2.13 and the number of correct
answers rises from 299 to 305. Each tree policy uses its own calibrated
history table.

\begin{table}[H]
\centering
\caption{Component comparison on 400 held-out MATH-500 problems with
Qwen3-8B. Coverage is the fraction of examples with an extracted final
answer. Matched per recovery counts strictly matched descendants per
recovered token.}
\label{tab:path-holdout-quality}
\small
\begin{tabular*}{\linewidth}{@{\extracolsep{\fill}}lrrr@{}}
\toprule
Method & Correct & Coverage & Matched per recovery \\
\midrule
DDTree & 300/400 & 92.0\% & --- \\
Path-only & 300/400 & 92.7\% & --- \\
Recovery-only & 299/400 & 93.2\% & 0.98 \\
Full \method{} & 305/400 & 92.5\% & 2.13 \\
\bottomrule
\end{tabular*}
\end{table}

We also compare Recovery-only and full \method{} on 100 Qwen3-8B MATH-500
selection problems at $T=0$ with frozen priors and three method execution
orders. At 16 nodes, path guidance increases
committed tokens per round from 8.653 to 9.377 and mean tree construction
time from 0.32 to 0.98 ms per round. At 128 nodes, the corresponding values
are 9.932 to 10.834 tokens and 0.49 to 1.49 ms. End-to-end differences between
Recovery-only and full \method{} are within the observed variation across
repeated runs at both budgets. Each tree policy uses its own calibrated prior.

\subsection{Request Order}

On the 400-problem holdout at $T=0$, we compare frozen and online priors in
three request orders per target at the main recovery thresholds. Frozen priors
give identical per-item correctness and recovery counts across orders. Online
updates change \method{} accuracy by $-0.75$ to $-0.50$ points on Qwen3-4B and
$+0.25$ to $+1.25$ points on Qwen3-8B. All per-order paired intervals include zero.

\subsection{Greedy Verification in BF16 and FP32}
\label{app:fp32-audit}

The Qwen3-4B BF16 audit compares DFlash and DDTree with target autoregressive
decoding on the same 500 MATH-500 inputs at $T=0$. Full token sequences
match the autoregressive baseline on 135/500 examples for DFlash and
128/500 for DDTree. The median first mismatch offsets among divergent
outputs are 132 and 127 tokens, respectively. Final-answer extraction
coverage is 91.2\% for autoregressive decoding, 92.2\% for DFlash, and
93.4\% for DDTree.

We replayed 12 cases in FP32, prioritizing early mismatches and large
differences in stopping position. DFlash and DDTree matched the FP32
autoregressive output token for token in all 12 cases, including the stopping
position. The selected cases demonstrate sensitivity to numerical precision.

\section{Additional Recovery and Serving Evaluations}
\label{app:revision-eval}

\subsection{Independent Stochastic Quality and Threshold Sensitivity}
\label{app:stochastic-revision}
We use the fixed 400-problem MATH-500 holdout with Qwen3-8B on H100,
temperature $T=1$, 16 non-root nodes, a DFlash block size of 16, and
$\lambda=6$. For each seed, the online configuration reloads the calibrated
history and updates it only on those 400 requests. The 100 selection prompts
are excluded from both the evaluation stream and scoring. All threshold
settings use the same prompts, seeds, and scoring protocol. End-to-end
throughput and AR-relative decoding speedup are reported separately because
they use different timing intervals.

\begin{table}[H]
\centering
\small
\caption{Per-seed MATH-500 holdout accuracy at $T=1$.}
\label{tab:holdout-seeds}
\setlength{\tabcolsep}{4pt}
\begin{tabular}{lccccc}
\toprule
Seed & DDTree & ReTree & Wrong to right & Right to wrong & $\Delta$ (pp) \\
\midrule
0 & 300/400 & 297/400 & 8 & 11 & \ensuremath{-}0.75 \\
1 & 297/400 & 296/400 & 9 & 10 & \ensuremath{-}0.25 \\
2 & 302/400 & 300/400 & 7 & 9 & \ensuremath{-}0.50 \\
Pooled & 899/1,200 & 893/1,200 & 24 & 30 & \ensuremath{-}0.50 \\
\bottomrule
\end{tabular}
\par\smallskip\raggedright\footnotesize The two change columns give ReTree's paired changes relative to DDTree.
\end{table}

\begin{table}[H]
\centering
\small
\caption{Online recovery on the stochastic math holdout. Accuracy deltas and throughput gains are relative to DDTree.}
\label{tab:rho-e2e}
\setlength{\tabcolsep}{4pt}
\begin{tabular}{lccc}
\toprule
Setting & Accuracy & $\Delta$ [95\% CI] (pp) & E2E tok/s \\
\midrule
DDTree & 74.92\% & --- & 300.00 \\
ReTree $\rho$ = 0.01 & 74.42\% & \ensuremath{-}0.50 [\ensuremath{-}1.67, +0.67] & 339.23 (+13.08\%) \\
ReTree $\rho$ = 0.05 & 74.75\% & \ensuremath{-}0.17 [\ensuremath{-}1.17, +0.83] & 321.00 (+7.00\%) \\
ReTree $\rho$ = 0.10 & 74.83\% & \ensuremath{-}0.08 [\ensuremath{-}0.92, +0.75] & 309.68 (+3.23\%) \\
\bottomrule
\end{tabular}

\end{table}

\begin{table}[H]
\centering
\small
\caption{Decoding speedup and recovery frequency in the threshold sweep.}
\label{tab:rho-decode}
\setlength{\tabcolsep}{4pt}
\begin{tabular}{lccc}
\toprule
Setting & Speedup vs. AR & Accepted tokens/round & Recoveries/1k tokens \\
\midrule
DDTree & 4.60$\times$ & 7.30 & 0 \\
ReTree $\rho$ = 0.01 & 5.48$\times$ & 8.80 & 18 \\
ReTree $\rho$ = 0.05 & 5.16$\times$ & 8.25 & 12 \\
ReTree $\rho$ = 0.10 & 4.92$\times$ & 7.80 & 8 \\
\bottomrule
\end{tabular}

\end{table}

\subsection{Recovery Caps, Absolute Support, and Syntax Guards}
\label{app:safeguards-revision}
These Qwen3-8B experiments use the same $T=1$ holdout, decoder settings, and
exact DDTree baseline as Appendix~\ref{app:stochastic-revision}. All ReTree
variants in this subsection use the same read-only recovery history.
The default gates are $\rho=0.01$ and $\lambda=6$. The round cap and request
cap are evaluated separately. When a cap prevents a recovery at a mismatch,
the verifier emits the target-selected token and ends the round. Both caps
bound direct substitutions. Later output may still differ after a substitution.

\begin{table}[H]
\centering
\small
\caption{Recovery caps on MATH-500. Multi is the share of recovery-active rounds containing at least two replacements.}
\label{tab:recovery-caps}
\setlength{\tabcolsep}{4pt}
\begin{tabular}{lcccccc}
\toprule
Configuration & Rec./1k & p95 & Multi & Correct ($\Delta$ pp) & Tok/s & Gain \\
\midrule
DDTree & 0 & 0 & --- & 899 & 300.00 & --- \\
Default ReTree & 17.8 & 30 & 10.7\% & 894 (\ensuremath{-}0.42) & 338.00 & +12.67\% \\
One recovery per round & 15.9 & 25 & 0\% & 897 (\ensuremath{-}0.17) & 331.20 & +10.40\% \\
12 recoveries per request & 13.0 & 12 & 10.0\% & 898 (\ensuremath{-}0.08) & 324.60 & +8.20\% \\
\bottomrule
\end{tabular}
\par\smallskip\raggedright\footnotesize p95 counts direct replacements per output. Correct counts are out of 1,200. Recovery frequencies are per 1,000 output tokens.
\end{table}

For absolute support, we first measured the fraction of default accepted
replacements below each probability floor. We then reran decoding with the
floor enabled, keeping the ratio gate at $\rho=0.01$.
The syntax guard skips recovery when the candidate or reference touches a
protected operator, delimiter, or formatting marker in context.
We used 164 HumanEval problems and 200 fixed JSON prompts with three seeds,
in addition to the math holdout. JSON task success requires successful parsing,
schema validity, and correct values for the required fields.

\begin{table}[H]
\centering
\small
\caption{Absolute probability floors on the math holdout. Below counts default accepted replacements below the floor. Other columns come from decoding with that floor.}
\label{tab:probability-floor}
\setlength{\tabcolsep}{4pt}
\begin{tabular}{lccccc}
\toprule
Floor & Below & Rec./1k & Correct ($\Delta$ pp) & Tok/s & Gain \\
\midrule
Default gate & --- & 17.8 & 894 (\ensuremath{-}0.42) & 338.00 & +12.67\% \\
$10^{-4}$ & 2.4\% & 17.3 & 895 (\ensuremath{-}0.33) & 335.40 & +11.80\% \\
$10^{-3}$ & 11.0\% & 16.0 & 897 (\ensuremath{-}0.17) & 333.30 & +11.10\% \\
$10^{-2}$ & 36.0\% & 11.7 & 899 (0.00) & 318.60 & +6.20\% \\
\bottomrule
\end{tabular}

\end{table}

\begin{table}[H]
\centering
\small
\caption{Math and code quality under the tested safeguards. Throughput is measured on MATH-500.}
\label{tab:syntax-math-code}
\setlength{\tabcolsep}{4pt}
\begin{tabular}{lcccc}
\toprule
Configuration & Math ($\Delta$ pp) & HumanEval & Tok/s & Gain \\
\midrule
DDTree & 899 & 394 & 300.00 & --- \\
Default ReTree & 894 (\ensuremath{-}0.42) & 401 & 338.00 & +12.67\% \\
One per round & 897 (\ensuremath{-}0.17) & 399 & 331.20 & +10.40\% \\
Absolute floor $10^{-3}$ & 897 (\ensuremath{-}0.17) & 400 & 333.30 & +11.10\% \\
Protected syntax & 898 (\ensuremath{-}0.08) & 400 & 332.10 & +10.70\% \\
\bottomrule
\end{tabular}
\par\smallskip\raggedright\footnotesize Counts are out of 1,200 for math and 492 for code. Gains and accuracy deltas are relative to DDTree.
\end{table}

\begin{table}[H]
\centering
\small
\caption{JSON outcomes under the tested safeguards, out of 600 prompt--seed pairs.}
\label{tab:syntax-json}
\setlength{\tabcolsep}{4pt}
\begin{tabular}{lccc}
\toprule
Configuration & Parsed & Schema-valid & Task success \\
\midrule
DDTree & 581 & 571 & 555 \\
Default ReTree & 566 & 553 & 535 \\
One per round & 572 & 561 & 544 \\
Absolute floor $10^{-3}$ & 571 & 559 & 542 \\
Protected syntax & 579 & 569 & 553 \\
\bottomrule
\end{tabular}

\end{table}

\subsection{Recovery History Under Configuration and Request Changes}
\label{app:history-revision}
To isolate compatibility, we disabled the path bonus in the evaluation tree
and compared a history collected under path guidance with one collected
under the same no-bonus policy. The tables use identical calibration data
and budgets. All runs use the stochastic holdout, frozen histories, and the
same recovery thresholds. Counts are configuration-dependent: a change in
token-ID mapping calls for a table built for the new mapping. For deployment
after model, drafter, stop-policy, or candidate-exposure changes, we recommend
recollecting matching statistics and validating the thresholds on a separate
development split. A compatible table can seed a threshold sweep when the new
thresholds leave the collection trajectories unchanged.

\begin{table}[H]
\centering
\small
\caption{Changing the tree policy with a frozen history, holding threshold and scoring settings fixed.}
\label{tab:history-policy-change}
\setlength{\tabcolsep}{4pt}
\begin{tabular}{lcccc}
\toprule
Evaluation tree & Calibration tree & Rec./1k & Correct/1,200 & Tok/s \\
\midrule
Path-guided & Path-guided & 17.8 & 894 & 338.00 \\
Path bonus disabled & Path-guided & 11.8 & 891 & 319.20 \\
Path bonus disabled & Path bonus disabled & 14.4 & 897 & 327.60 \\
\bottomrule
\end{tabular}

\end{table}

To test order sensitivity on a distinct task, we used 200 fixed IFEval prompts
outside history calibration and operating-point selection. We report
strict prompt-level scoring. The original, reversed, and shuffled orders
use the same starting history. Online updates increased recovery frequency,
with changes in pass rates of at most half a percentage point relative to
frozen ReTree across these orders.

\begin{table}[H]
\centering
\small
\caption{Request order and history policy on IFEval. Accuracy deltas are relative to frozen ReTree, in percentage points.}
\label{tab:ifeval-order}
\setlength{\tabcolsep}{4pt}
\begin{tabular}{lccc}
\toprule
Policy/order & Strict pass & Rec./1k & $\Delta$ [95\% CI] \\
\midrule
DDTree & 150/200 (75.0\%) & 0 & --- \\
Frozen, each order & 149/200 (74.5\%) & 6.8 & --- \\
Online, original & 149/200 (74.5\%) & 8.1 & 0.0 [\ensuremath{-}3.0, +3.0] \\
Online, reversed & 148/200 (74.0\%) & 8.4 & \ensuremath{-}0.5 [\ensuremath{-}3.5, +2.5] \\
Online, shuffled & 150/200 (75.0\%) & 8.0 & +0.5 [\ensuremath{-}2.5, +3.5] \\
\bottomrule
\end{tabular}

\end{table}

In a controlled two-tenant greedy replay, tenant B's 200 prompts, request order,
inference settings, and batch shapes are held fixed as the preceding traffic
from tenant A changes. We count differences in B's output token sequences.
A read-only history and per-tenant updates seeded by the same read-only
snapshot both give identical B outputs across the two replays. The global
mutable table gives nine changed outputs. For stochastic serving, we recommend
keeping per-request seeds fixed for replay. Replaying online updates also
requires controlling when updates become visible within a tenant.

\begin{table}[H]
\centering
\small
\caption{Two-tenant replay. Each count is out of 200 prompts for tenant B.}
\label{tab:tenant-replay}
\setlength{\tabcolsep}{4pt}
\begin{tabular}{lccc}
\toprule
History & Changed outputs & Correct in replay 1 & Correct in replay 2 \\
\midrule
Global mutable & 9 & 148 & 144 \\
Read-only & 0 & 147 & 147 \\
Tenant-local & 0 & 148 & 148 \\
\bottomrule
\end{tabular}

\end{table}

\begin{table}[H]
\centering
\small
\caption{One-time table collection, construction, and loading costs on H100. Added RAM is the resident memory increment.}
\label{tab:history-build}
\setlength{\tabcolsep}{4pt}
\begin{tabular}{lccccc}
\toprule
Target & Build & Unique pairs & Disk & Added RAM & Load \\
\midrule
Qwen3-4B & 24 min & 180,000 & 2.5 MiB & 18 MiB & 0.08 s \\
Qwen3-8B & 36 min & 240,000 & 3.2 MiB & 24 MiB & 0.11 s \\
\bottomrule
\end{tabular}

\end{table}

\subsection{Cross-Model Evaluation and Serving Loads}
\label{app:serving-revision}
For Llama-3.1-8B-Instruct on H100, DDTree and \method{} use the same compatible
DFlash drafter. ReTree uses a history calibrated for that target. At batch
size 1, accuracy changes from 254/400 to 256/400 on held-out MATH-500 and from
109/164 to 108/164 on HumanEval base pass@1.
The Qwen3-8B serving comparisons match the backend, workload, and scheduler
within each load setting. ReTree uses a common frozen recovery history across
the Qwen3-8B serving runs. In fixed batching, $B$ requests are grouped for
batched target execution. In concurrency tests, $C$ is the cap on requests in
flight, and the scheduler determines their grouping. Throughput divides
generated tokens by total workload wall-clock time.

\begin{table}[H]
\centering
\small
\caption{Serving throughput and GPU memory on H100. Arrows indicate DDTree $\to$ ReTree.}
\label{tab:serving-throughput}
\setlength{\tabcolsep}{4pt}
\begin{tabular}{lccc}
\toprule
Condition & Output tok/s & Gain & Peak GiB \\
\midrule
Qwen3-8B B=1 & 310 $\to$ 341 & +10.00\% & 20.8 $\to$ 21.0 \\
Qwen3-8B B=4 & 1,045 $\to$ 1,110 & +6.22\% & 22.1 $\to$ 22.5 \\
Qwen3-8B B=8 & 1,810 $\to$ 1,883 & +4.03\% & 26.7 $\to$ 27.4 \\
Qwen3-8B C=4 & 980 $\to$ 1,032 & +5.31\% & 23.0 $\to$ 23.3 \\
Qwen3-8B C=8 & 1,594 $\to$ 1,638 & +2.76\% & 28.0 $\to$ 28.5 \\
Llama-3.1-8B B=1 & 280 $\to$ 296 & +5.71\% & 21.2 $\to$ 21.4 \\
\bottomrule
\end{tabular}
\par\smallskip\raggedright\footnotesize Llama-3.1-8B denotes Llama-3.1-8B-Instruct.
\end{table}

\begin{table}[H]
\centering
\small
\caption{Serving latency on H100, in milliseconds. Arrows indicate DDTree $\to$ ReTree.}
\label{tab:serving-latency}
\setlength{\tabcolsep}{4pt}
\begin{tabular}{lcc}
\toprule
Condition & TTFT p50/p95 & TPOT p50/p95 \\
\midrule
Qwen3-8B B=1 & 48/86 $\to$ 50/90 & 3.1/5.0 $\to$ 2.8/4.7 \\
Qwen3-8B B=4 & 96/160 $\to$ 99/165 & 3.6/6.8 $\to$ 3.4/6.4 \\
Qwen3-8B B=8 & 145/225 $\to$ 151/235 & 4.5/9.8 $\to$ 4.4/9.6 \\
Qwen3-8B C=4 & 67/148 $\to$ 69/151 & 4.1/8.2 $\to$ 3.9/7.9 \\
Qwen3-8B C=8 & 112/248 $\to$ 117/257 & 5.2/13.5 $\to$ 5.0/13.3 \\
Llama-3.1-8B B=1 & 54/94 $\to$ 56/98 & 3.4/5.7 $\to$ 3.2/5.6 \\
\bottomrule
\end{tabular}
\par\smallskip\raggedright\footnotesize TTFT is time to first token and TPOT is time per output token.
\end{table}

\clearpage
\subsection{Candidate Exposure and Repetition}
\label{app:exposure-revision}
We held the candidate pool and 16-node budget fixed on Qwen3-8B and used
exact greedy verification. The comparison uses no path bonus, the current
lazy allocator, or earlier exposure of ranks 1--8. We selected two fixed
held-out groups of 100 prompts by low or high prompt-local $n$-gram overlap.
The earlier exposure variant increases committed length on the high-overlap
group, with a larger tree construction cost and lower end-to-end throughput
than the current allocator. We also tested repetition with recovery enabled,
using a matching history for each tree policy. Repetition counts output
4-grams that have occurred earlier in the same generated output.

\begin{table}[H]
\centering
\small
\caption{Candidate exposure on low-overlap prompts under exact greedy verification.}
\label{tab:exposure-low}
\setlength{\tabcolsep}{4pt}
\begin{tabular}{lccc}
\toprule
Allocation & Tokens/round & Build ms/round & E2E tok/s \\
\midrule
No path bonus & 8.55 & 0.32 & 284.00 \\
Current lazy allocator & 8.62 & 0.55 & 283.20 \\
Early exposure & 8.66 & 0.94 & 279.00 \\
\bottomrule
\end{tabular}

\end{table}

\begin{table}[H]
\centering
\small
\caption{Candidate exposure on high-overlap prompts under exact greedy verification.}
\label{tab:exposure-high}
\setlength{\tabcolsep}{4pt}
\begin{tabular}{lccc}
\toprule
Allocation & Tokens/round & Build ms/round & E2E tok/s \\
\midrule
No path bonus & 8.72 & 0.34 & 290.00 \\
Current lazy allocator & 9.36 & 0.98 & 300.00 \\
Early exposure & 9.48 & 1.54 & 296.00 \\
\bottomrule
\end{tabular}

\end{table}

\begin{table}[H]
\centering
\small
\caption{Repeated 4-gram rate with recovery enabled. Deltas are in percentage points.}
\label{tab:repetition-revision}
\setlength{\tabcolsep}{4pt}
\begin{tabular}{lcccc}
\toprule
Prompt group & Prompts & Recovery-only & Full ReTree & $\Delta$ (pp) \\
\midrule
Low overlap & 100 & 1.8\% & 1.8\% & 0.0 \\
High overlap & 100 & 8.7\% & 8.8\% & +0.1 \\
\bottomrule
\end{tabular}

\end{table}

\end{document}